\documentclass[letterpaper]{article} 
\usepackage{aaai2027}  
\usepackage[hyphens]{url}  
\usepackage{graphicx} 
\usepackage{natbib}  
\usepackage{caption} 
\usepackage{algorithm}
\usepackage{algorithmic}

\usepackage{tabularx}
\newcolumntype{C}{>{\centering\arraybackslash}X}
\usepackage{multirow}
\usepackage{booktabs}

\usepackage{amsmath}
\usepackage{amssymb}

\usepackage{multirow}
\usepackage{newfloat}
\usepackage{listings}

\usepackage{xcolor}
\usepackage{capt-of}
\definecolor{promptbg}{gray}{0.965}
\definecolor{promptframe}{gray}{0.82}
\definecolor{promptcomment}{gray}{0.45}
\definecolor{ForestGreen}{RGB}{34,139,34}
\DeclareCaptionStyle{ruled}{labelfont=normalfont,labelsep=colon,strut=off} 
\floatstyle{ruled}
\newfloat{listing}{tb}{lst}{}
\floatname{listing}{Listing}

\usepackage{booktabs}
\usepackage{amssymb}
\usepackage{makecell}

\title{The Boundary Already Lies in Concepts: Concept-Matrix Learning for \\On-the-Fly Category Discovery}
\author{
    Yilun Ai\textsuperscript{\rm 1}\thanks{These authors contributed equally.\quad $^{\dagger}$Corresponding author.},
    Xinxiang Chen\textsuperscript{\rm 2}\textsuperscript{$\ast$},
    Chengkang Li\textsuperscript{\rm 1},
    Tao Zhu\textsuperscript{\rm 3},\\
    Haoran Liu\textsuperscript{\rm 4},
    Ruizhong Liu\textsuperscript{\rm 5},
    Tingzhang Luo\textsuperscript{\rm 6}\textsuperscript{$\dagger$}
}
\affiliations{
    \textsuperscript{\rm 1}The University of Texas at Austin,
    \textsuperscript{\rm 2}University of Southern California,\\
    \textsuperscript{\rm 3}Jiangxi University of Finance and Economics,
    \textsuperscript{\rm 4}Huazhong University of Science and Technology,\\
    \textsuperscript{\rm 5}The Hong Kong University of Science and Technology (Guangzhou),
    \textsuperscript{\rm 6}City University of Hong Kong\\
    yilunai0430@utexas.edu, xchen664@usc.edu
}

\begin{document}

\maketitle

\label{sec:abstract}
\begin{abstract}
On-the-fly category discovery (OCD) aims to recognize known categories and discover novel ones from an unlabeled data stream, using only labeled
known-class data for training.
Existing methods typically rely on compact hash codes as online category
identities. We systematically diagnose this design through two dedicated measures, intra-class inconsistency and per-dimension discriminative
information, revealing that hash codes are unstable within categories and
insufficiently discriminative across dimensions. This motivates a shift toward
visual concepts with explicit and compositional semantics.
To this end, we propose \textbf{CRAFT}
(\textbf{C}oncept-mat\textbf{R}ix le\textbf{A}rning
\textbf{F}or on-\textbf{T}he-fly category discovery), which establishes a new
concept-based paradigm for OCD by replacing conventional hash codes with
structured concept activations as category identities. We first extract
image-level visual attributes with an LVLM and canonicalize them into a shared
binary image--concept matrix. Guided by this matrix, CRAFT learns
representations in two stages: It first grounds each bottleneck dimension in an explicit visual concept and
then freezes the bottleneck, performing concept-guided contrastive learning
with concept-dissimilar same-class samples as hard positives and
concept-similar cross-class samples as hard negatives. At inference, class prototypes and
adaptive similarity thresholds in the concept-activation space enable
immediate category assignment and novel-category creation. Experiments on eight
fine-grained OCD benchmarks establish new state-of-the-art performance and
validate concept activations as more stable and discriminative category
identities than hash codes. Code is available at \url{https://github.com/qiancunayllen/CRAFT}.

\end{abstract}

\section{Introduction}

\begin{figure*}
    \centering
    \includegraphics[width=0.9\linewidth]{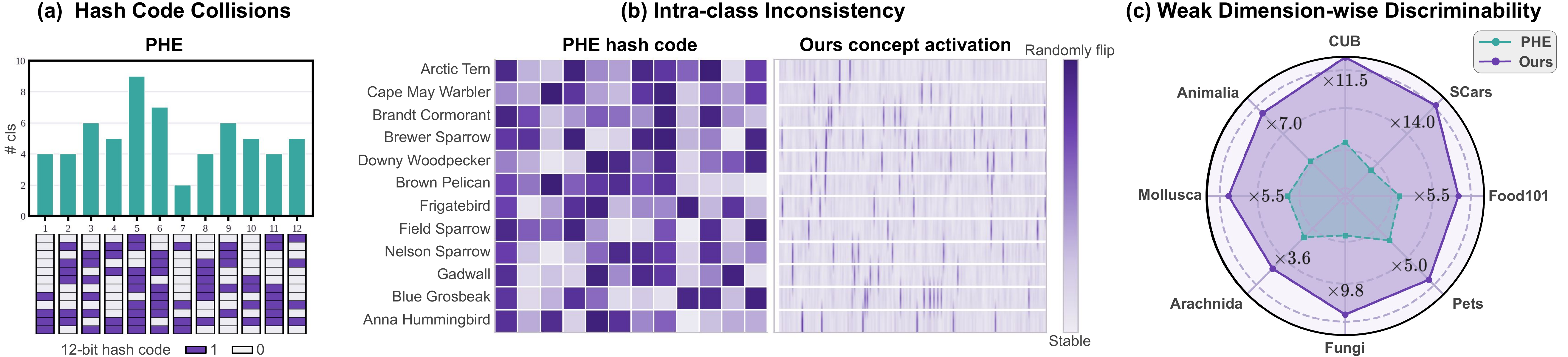}
    \caption{Hash codes are unstable and weakly discriminative as category
identities.
(a) Each bar denotes a distinct 12-bit code, and its height is the number of
novel classes mapped to it.
(b) Intra-class flip probabilities of PHE hash bits and our concept
activations; darker colors indicate more frequent flips.
(c) Our concept dimensions are more informative about category identity ($\mathrm{anMI}$) than PHE hash bits, across eight datasets.}
    \label{fig:HashWeakness}
\end{figure*}

Visual recognition in the open world requires models to accommodate categories
beyond those observed during training~\cite{li2026exploring,li2026maris}. Novel Category Discovery
(NCD)~\cite{NCD,NCLNCD,AutoNovel,UNO,luo2026stroke} and Generalized Category Discovery
(GCD)~\cite{GCD,DCCL,CMS,SPTNet,ProtoGCD,luo2026dig} address this problem by discovering novel categories
from unlabeled data, and have been extended to parametric~\cite{SimGCD},
fine-grained~\cite{FGCD}, multi-modal~\cite{TextGCD,GET,LLH},
incremental~\cite{IGCD}, continual~\cite{MetaGCD,PromptCCD,Happy,Goal},
long-tailed~\cite{LongtailedHankai}, and domain-robust~\cite{HiLo} settings.
These formulations, however, generally process unlabeled samples in batches or
stages. OCD~\cite{SMILE, DiffGRE,LFR,LTC} instead requires an
irrevocable decision for every arriving sample: it must be assigned to an
encountered category or initiate a new one without access to future samples or
offline clustering~\cite{MDRO,CG-MAE,FedRSMVC}.

To support such immediate decisions, existing OCD methods~\cite{PHE,LiDAR,ADHL} represent samples and categories with compact hash codes for efficient storage and online comparison. Despite their efficiency, a fundamental question remains underexplored:
\emph{whether hash codes can serve as reliable category identities.}
To our knowledge, we provide the first systematic analysis through two key
properties: intra-class consistency and per-dimension discriminability
(Sec.~\ref{sec:motivation}). Existing hash representations fail on both:
same-class samples produce unstable signatures, while individual bits carry
little category information (Fig.~\ref{fig:HashWeakness}). These failures
suggest that arbitrary binary dimensions lack the structured visual semantics
needed for category identity, motivating our shift to reusable and
compositional visual concepts.

Our perspective departs from part-aware category discovery
methods~\cite{PartCo,APL,dai2026towards}, which use local correspondences as auxiliary cues
for representation refinement. We instead treat visual concepts as the
coordinates of category identity, representing known and novel categories by distinct activation patterns in a shared concept space. However, existing language-guided Concept Bottleneck Models (CBM)~\cite{Labo,LM4CV,PCBM} derive concepts solely from class
names or textual descriptions without observing individual images, and thus
cannot reliably capture the attributes present in each sample. Moreover, class
supervision may encourage the bottleneck to encode category shortcuts through
implicit co-activation patterns rather than faithfully predict concept
presence~\cite{VLG-CBM,PPBCL,CBMI}, limiting its transfer to novel categories.

These challenges point to a clear design principle: concept coordinates must
be grounded in image-specific visual evidence~\cite{luo2026cross,li2025stitchfusion} and remain semantically stable
under discriminative learning. Guided by this principle, we introduce
\textbf{CRAFT}, a \textbf{C}oncept-mat\textbf{R}ix
le\textbf{A}rning framework \textbf{F}or on-\textbf{T}he-fly category
discovery. CRAFT extracts and canonicalizes concepts from individual support
images to construct a shared binary image--concept matrix. We first use this
matrix to ground each bottleneck dimension in an explicit visual concept.
Rather than adopting standard supervised contrastive learning, which defines
sample relations solely by class labels and is therefore too coarse to capture
fine-grained category structure, we freeze the bottleneck and use the concept
matrix to identify more informative pairs. Concept-dissimilar samples from the
same class form hard positives, whereas concept-similar samples from different
classes form hard negatives. At inference, categories are represented by
prototypes in the same concept coordinate space, where class-adaptive
thresholded matching enables online assignment and novel-category creation.

Our main contributions are summarized as follows.
(\textbf{I}) We characterize two fundamental limitations of hash-based category
identities: unstable intra-class signatures and weak dimension-wise
discriminability.
(\textbf{II}) To our knowledge, CRAFT is the first OCD framework to unify
representation learning and online discovery in an image-grounded concept
space, where categories are defined by structured concept activation patterns.
(\textbf{III}) We construct an image--concept matrix to establish semantically
grounded concept coordinates and use its structure to guide contrastive learning,
with concept-dissimilar same-class samples as positives and concept-similar
cross-class samples as negatives. At inference, class-adaptive prototype
matching performs category assignment and creation directly in the same
concept space.
(\textbf{IV}) Experiments on eight fine-grained OCD benchmarks establish new
state-of-the-art performance and validate the superior stability and
discriminability of concept-based category identities.

\section{What Is Missing in Hash-based OCD?}
\label{sec:motivation}

In hash-based OCD, an incoming sample $x$ is encoded into a binary code
$b(x)\in\{0,1\}^{L}$ and matched against the category codes maintained in
memory. It is assigned to the most similar category when their similarity
exceeds an acceptance threshold; otherwise, it initializes a new category.
Thus, a hash code does not merely represent a sample---it governs the birth
and reuse of categories.
This leads to an OCD-specific question beyond the global separability of the
hash space: \emph{whether hash codes can serve as reliable category identities}. We argue that a reliable category identity should exhibit two key properties: consistency
across instances of the same category, and discriminative evidence for
category assignment from each dimension. To quantify them, we
introduce the following metrics.

\noindent\textbf{Definition~I (Intra-class Inconsistency $d^{\mathrm{intra}}$).}
To assess whether same-class instances remain consistent across representation
dimensions, we measure their average per-dimension disagreement.
Let $B_{ij}\in\{0,1\}$ denote the binary value of image $i$ at dimension $j$,
$\mathcal{I}_c$ the sample set of class $c$, $n_c=|\mathcal{I}_c|$,
$C$ the number of classes, and $L$ the representation dimensionality.
The activation rate of dimension $j$ within class $c$ is
$p_{cj}=\frac{1}{n_c}\sum_{i\in\mathcal{I}_c}B_{ij}$.
The resulting intra-class inconsistency is
\begin{equation}
\small
    d^{\mathrm{intra}}
    =\frac{1}{C}\sum_{c=1}^{C}\frac{2}{L}
    \sum_{j=1}^{L}p_{cj}(1-p_{cj}),
    \label{eq:dintra}
\end{equation}
where $2p_{cj}(1-p_{cj})$ is the probability that two randomly sampled
same-class images disagree on dimension $j$. Thus, a lower
$d^{\mathrm{intra}}$ indicates a more stable intra-class signature.
Averaged across eight datasets, PHE achieves $d^{\mathrm{intra}}=0.29$
on novel classes, indicating substantial within-class fluctuations across
its dimensions (Fig.~\ref{fig:HashWeakness}b), which fragment a single
category into multiple online identities.

\noindent\textbf{Definition~II (Activation-normalized Mutual Information
$\mathrm{anMI}$).}
As shown in Fig.~\ref{fig:HashWeakness}a, PHE frequently maps distinct novel
categories to the same hash code, exposing the limited discriminability of its
binary signatures. To trace this code-level failure to individual dimensions,
we measure how much category-discriminative information is carried by each
binary coordinate. Let $Y$ be the ground-truth class variable,
$B_j\in\{0,1\}$ the activation state of dimension $j$, and
$f_j=P(B_j{=}1)$ its activation rate. We use the standard mutual information
$I(Y;B_j)=H(Y)-H(Y\mid B_j)$, where
$H(Y\mid B_j)=\sum_{b\in\{0,1\}}P(B_j{=}b)H(Y\mid B_j{=}b)$ accounts for
the evidence provided by both activation and non-activation. To compare
representations with different dimensionality and sparsity, we normalize the
summed marginal mutual information by the expected number of active dimensions:
\begin{equation}
\small
    \mathrm{anMI}
    =\frac{\sum_j I(Y;B_j)}{\sum_j f_j}
    =\frac{\sum_j I(Y;B_j)}
    {\mathbb{E}[\lVert\mathbf{B}\rVert_0]}.
    \label{eq:anmi}
\end{equation}
Thus, $\mathrm{anMI}$ measures the average category-discriminative information
per expected active dimension. Averaged across eight datasets,
PHE achieves only $\mathbf{0.36}$ activation-normalized bits
(Fig.~\ref{fig:HashWeakness}c), indicating that its binary coordinates provide
limited evidence for distinguishing categories relative to their activation
budget.

Together, these results show that hash codes are unstable within categories
and weakly discriminative at the dimension level. This motivates replacing
arbitrary binary coordinates with explicit, decoupled visual concepts.   As a preview, our concept-based representation substantially improves
along both dimensions across all eight datasets
(Fig.~\ref{fig:HashWeakness}b--c), with a detailed analysis provided in
Sec.~\ref{sec:rep_quality}.

\begin{figure}[t]
    \centering
    \includegraphics[width=1\linewidth]{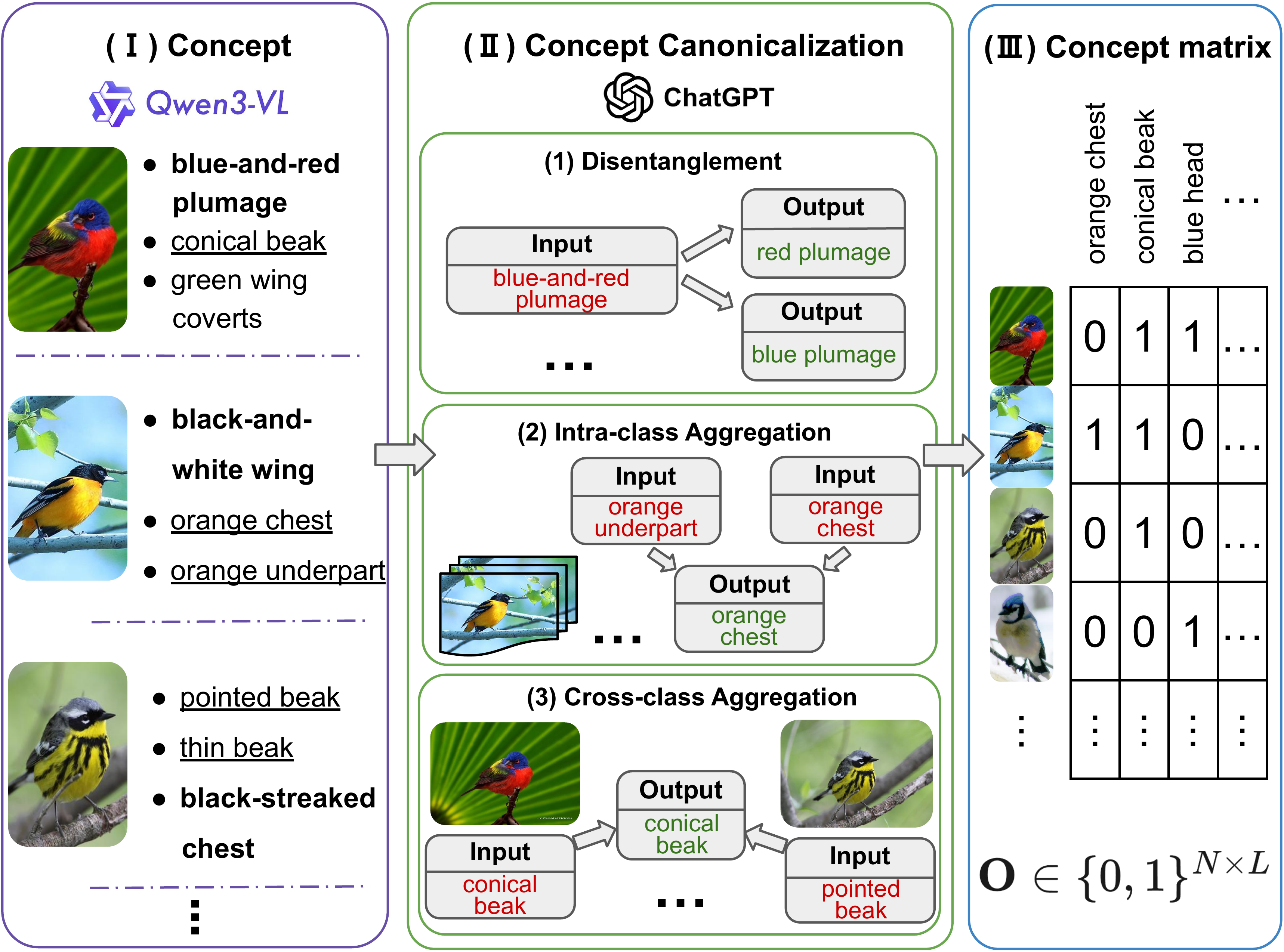}
    \caption{Image--concept matrix construction.
    We extract image-level concepts, disentangle and canonicalize them within
    and across classes, and assemble the retained concepts into a shared
    image--concept matrix.}
    \label{fig:concept_construct}
\end{figure}

\begin{figure*}[t]
    \centering
    \includegraphics[width=0.9\linewidth]{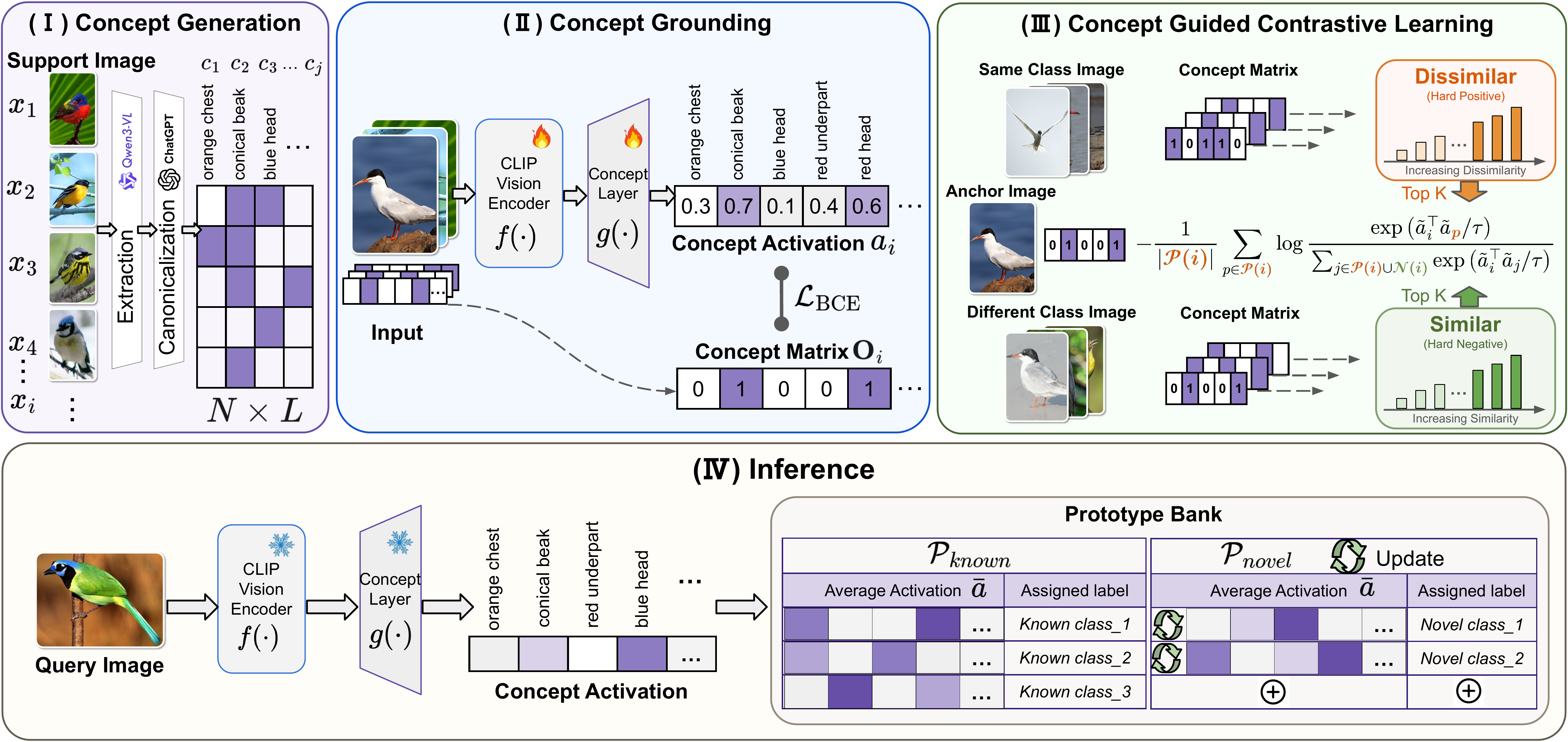}
    \caption{Overview of CRAFT.
    We construct an image--concept matrix from support images, use it for
    concept grounding and concept-guided hard-pair learning in two stages,
    and perform prototype-based online discovery in the learned concept space.}
    \label{fig:pipeline}
\end{figure*}

\section{Method}
\label{sec:method}

\paragraph{Problem Setting.}
OCD consists of a labeled support set
$\mathcal{D}_S=\{(x_i,y_i)\}_{i=1}^{N}\subseteq
\mathcal{X}\times\mathcal{Y}_S$ for training and a query set
$\mathcal{D}_Q=\{(x_t,y_t)\}_{t=1}^{M}\subseteq
\mathcal{X}\times\mathcal{Y}_Q$ for testing, where
$\mathcal{Y}_S\subseteq\mathcal{Y}_Q$ and the query set contains both known and
novel categories. At test time, query samples arrive sequentially and must be assigned immediately
to an existing category or used to initialize a new one, without access to
future samples, offline clustering, or prior knowledge of the number of novel
categories.
Query labels are used only for evaluation.


\paragraph{Method overview.}
As shown in Fig.~\ref{fig:pipeline}, CRAFT first constructs a shared image--concept matrix from image-level
concepts extracted and canonicalized over the support set.
This matrix supports two decoupled training stages: concept grounding
optimizes $\mathcal{L}_{\mathrm{BCE}}$ to align each bottleneck dimension
with an explicit visual concept, while concept-guided hard-pair learning
freezes the CBL and optimizes $\mathcal{L}_{\mathrm{con}}$ to organize
category-level structure.
Each stage thus has a single, distinct objective rather than jointly balancing multiple losses.
The learned concept activations are then used directly for prototype-based
online discovery.

\subsection{Image--Concept Matrix Construction}
\label{sec:pool}

Existing language-guided CBMs cannot reliably indicate whether a concept is
present in a specific image, or rely on post-hoc grounding that provides
unreliable concept supervision.
We instead construct concept labels directly from individual support images (Fig.~\ref{fig:concept_construct}).

\paragraph{Concept extraction.}
For each support image $x_i$, we use a vision--language model
(Qwen3-VL-235B) \cite{qwen3} to extract the visual concepts explicitly present in the image~\cite{dai2026partial}.
Each concept is expressed as a part--value phrase, e.g.,
\textit{conical beak}.
We retain only persistent physical attributes, including color, shape, texture,
and markings, while excluding intensity modifiers, negations, part-to-part
relations, and category names to avoid ambiguous concepts and direct leakage of
class identity.

\paragraph{Concept canonicalization.}
The raw descriptions contain compound phrases that bind multiple concepts and
different expressions referring to the same visual concept.
The former prevents one dimension from representing a single concept, while
the latter produces redundant and category-specific coordinates that cannot be
reliably reused by novel categories.

We therefore use a language model (GPT-5.5) to disentangle compound phrases,
merge equivalent descriptions within each class, and further consolidate
cross-class concepts sharing the same part and attribute type, as illustrated
in Fig.~\ref{fig:concept_construct}(II).
This produces a shared vocabulary
$\mathcal{C}$ of $L$ atomic and cross-image comparable concepts.

\paragraph{Image--concept matrix.}
Each support image $x_i$ is represented by a binary concept vector
$\mathbf{o}_i\in\{0,1\}^{L}$, where $o_{ij}=1$ if the $j$-th concept is present in $x_i$.
Stacking all support vectors yields the image--concept matrix
$\mathbf{O}=[\mathbf{o}_1,\ldots,\mathbf{o}_N]^{\top}\in\{0,1\}^{N\times L}$.
This matrix provides dimension-wise supervision for concept grounding and
fine-grained sample relations for subsequent hard-pair selection.
Full   implementation details are provided in Appendix~B.

\subsection{Concept Grounding}
\label{sec:grounding}

We use a CLIP image encoder $\phi(\cdot)$ as the visual backbone, followed by a
linear concept bottleneck layer (CBL) $g(\cdot)$:
\begin{equation}
\small
\mathbf{z}_i
=
g\!\left(\phi(x_i)\right)
\in\mathbb{R}^{L},
\qquad
\mathbf{a}_i
=
\sigma(\mathbf{z}_i)
\in[0,1]^{L},
\label{eq:activation}
\end{equation}
where $a_{ij}$ predicts the presence of the $j$-th concept in image $x_i$.
Since multiple concepts may occur in one image, we formulate grounding as
multi-label prediction and train the last ViT block together with the CBL using
weighted binary cross-entropy:
\begin{equation}
\small
\mathcal{L}_{\mathrm{BCE}}
=
-\frac{1}{N}
\sum_{i=1}^{N}
\sum_{j=1}^{L}
\left[
w_j o_{ij}\log a_{ij}
+
(1-o_{ij})\log(1-a_{ij})
\right],
\label{eq:bce}
\end{equation}
where $w_j$ is the negative-to-positive ratio of the $j$-th concept, compensating
for sparse positive labels.

By directly supervising the presence of each image-level concept, this stage
grounds every output dimension in its designated visual attribute and prevents
shortcut learning that would reduce concept prediction to implicit class
encoding.

\subsection{Concept-Guided Contrastive Learning}
\label{sec:contrast}

Concept grounding establishes semantically aligned coordinates, but does not
explicitly organize them for category discrimination.
Standard supervised contrastive learning is also too coarse for this purpose:
it defines sample relations solely by class labels, uniformly pulling together
all same-class instances and potentially over-compressing their fine-grained
concept variations.
We therefore use the concept matrix to identify the pairs that most require
intra-class alignment or inter-class separation.

For two support samples $i$ and $j$, we measure their concept overlap using
cosine similarity,
$s_{ij}=\mathbf{o}_i^{\top}\mathbf{o}_j/(\lVert\mathbf{o}_i\rVert_2\lVert\mathbf{o}_j\rVert_2)$.
For each anchor $i$, we select the $k_p$ least concept-similar samples from
the same class as hard positives $\mathcal{P}(i)$, and the $k_n$ most
concept-similar samples from different classes as hard negatives
$\mathcal{N}(i)$.

In this stage, we freeze the CBL and update only the last block of the visual
backbone. (This design choice is ablated in Appendix~C.)
Let $\tilde{\mathbf{a}}_i=\mathbf{a}_i/\lVert\mathbf{a}_i\rVert_2$ denote the normalized concept
activation.
The contrastive loss for anchor $i$ is
\begin{equation}
\small
\mathcal{L}_{\mathrm{con}}(i)
=
-\frac{1}{|\mathcal{P}(i)|}
\sum_{p\in\mathcal{P}(i)}
\log
\frac{
\exp(\tilde{\mathbf{a}}_i^{\top}\tilde{\mathbf{a}}_p/\tau)
}{
\sum_{j\in\mathcal{P}(i)\cup\mathcal{N}(i)}
\exp(\tilde{\mathbf{a}}_i^{\top}\tilde{\mathbf{a}}_j/\tau)
},
\label{eq:con}
\end{equation}
where $\tau$ is the temperature.
Same-class samples with already similar concept labels are not repeatedly
pulled closer, avoiding excessive distortion of the intra-class representation
structure.
Instead, hard positives stabilize the most dissimilar instances within each
class, while hard negatives sharpen the boundaries between visually confusable
categories.

\subsection{Online Inference}
\label{sec:infer}

At test time, the model is frozen and each image is represented by its
$\ell_2$-normalized concept activation $\tilde{\mathbf{a}}$.
Let $\Pi(\mathbf{u})=\mathbf{u}/\lVert\mathbf{u}\rVert_2$ denote projection onto the unit sphere.
For each known class $c$, let $\mathcal{I}_c=\{i\mid y_i=c\}$ denote its support
samples, and define its prototype as
$\boldsymbol{\mu}_c=\Pi\bigl(\sum_{i\in\mathcal{I}_c}\tilde{\mathbf{a}}_i\bigr)$.

\paragraph{Class-adaptive threshold.}
To adapt to each class's intra-class similarity distribution, we derive its
acceptance threshold from its own support samples.
For every $i\in\mathcal{I}_c$, we form the leave-one-out (LOO) prototype
$\boldsymbol{\mu}_c^{-i}=\Pi\bigl(\sum_{j\in\mathcal{I}_c\setminus\{i\}}\tilde{\mathbf{a}}_j\bigr)$
and compute $r_i=\tilde{\mathbf{a}}_i^\top\boldsymbol{\mu}_c^{-i}$.
The threshold $\theta_c$ is set to the $p$-th percentile of
$\{r_i:i\in\mathcal{I}_c\}$, avoiding the self-similarity bias caused by including a
sample in its own prototype.

\paragraph{Online category assignment.}
The prototype bank $\mathcal{Y}^{(t)}=\mathcal{Y}_S\cup\mathcal{Y}^{(t)}_{\mathrm{new}}$ is initialized with the known prototypes and their
class-specific thresholds.
Because newly discovered categories initially contain few observations, they
share a relaxed threshold
$\theta_{\mathrm{new}}
=\rho\,\operatorname{median}_{c\in\mathcal{Y}_S}(\theta_c)$,
where $\rho\in(0,1)$.
For an incoming query activation $\tilde{\mathbf{a}}_t$, we first identify the
categories whose similarities exceed their respective thresholds and then
select the most similar one:
\begin{equation}
\small
\mathcal{A}_t
=
\left\{
c\in\mathcal{Y}^{(t)} \mid
\tilde{\mathbf{a}}_t^\top\boldsymbol{\mu}_c \geq \bar{\theta}_c
\right\},
\qquad
\hat{y}_t
=
\arg\max_{c\in\mathcal{A}_t}
\tilde{\mathbf{a}}_t^\top\boldsymbol{\mu}_c,
\label{eq:assignment}
\end{equation}
where $\bar{\theta}_c=\theta_c$ for known classes and
$\bar{\theta}_c=\theta_{\mathrm{new}}$ for discovered novel classes.
If $\mathcal{A}_t=\varnothing$, the query initializes a new category with
$\tilde{\mathbf{a}}_t$ as its prototype.

Known-class prototypes remain fixed, whereas the prototype of a discovered
novel class $c$ is updated as
$\boldsymbol{\mu}_c^{(t)}
=\Pi\bigl(\beta\boldsymbol{\mu}_c^{(t-1)}+(1-\beta)\tilde{\mathbf{a}}_t\bigr)$,
where $\beta$ is the momentum coefficient.
Each query is therefore assigned upon arrival, while novel categories are
created and updated without future observations or offline re-clustering.

\section{Experiments}
\label{sec:exp}

\subsection{Experimental Setup}
\label{sec:setup}

\begin{table*}[ht]
\small
\centering
\setlength{\tabcolsep}{3pt}        
\newcolumntype{C}{>{\centering\arraybackslash}X} 
\begin{tabularx}{\textwidth}{l|CCC|CCC|CCC|CCC||CCC}
\toprule
\multirow{2}{*}{Method} & \multicolumn{3}{c|}{\textbf{CUB}} & \multicolumn{3}{c|}{\textbf{Stanford Cars}} & \multicolumn{3}{c|}{\textbf{Oxford Pets}} & \multicolumn{3}{c||}{\textbf{Food101}} & \multicolumn{3}{c}{\textbf{Average}} \\
 & All & Old & New & All & Old & New & All & Old & New & All & Old & New & All & Old & New \\
\midrule
SMILE  & 32.2 & 50.9 & 22.9 & 26.2 & 46.7 & 16.3 & 41.2 & 42.1 & 40.7 & 24.0 & 54.6 & 8.4 & 30.9 & 48.6 & 22.1 \\
PHE  & 36.4 & 55.8 & 27.0 & 31.3 & 61.9 & 16.8 & 48.3 & 53.8 & 45.4 & 29.1 & 64.7 & 11.1 & 36.3 & 59.1 & 25.1 \\
DiffGRE  & 42.5 & 54.4 & 36.5 & 27.7 & 48.1 & 17.8 & 49.6 & 50.1 & 49.3 & - & - & - & - & - & - \\
AGE  & \underline{46.3} & 59.8 & \underline{39.4} & 34.8 & 62.7 & 21.3 & 61.5 & \underline{66.5} & 58.8 & 30.5 & \underline{70.0} & 10.4 & 43.3 & 64.8 & 32.5 \\
TALON & 45.5 & \underline{60.7} & 37.8 & \underline{53.5} & \underline{74.2} & \underline{43.6} & \underline{64.0} & 65.4 & \underline{63.3} & \underline{50.3} & 66.2 & \textbf{42.2} & \underline{53.3} & \underline{66.6} & \underline{46.7} \\
\textbf{CRAFT (Ours)} & \textbf{49.2} & \textbf{60.9} & \textbf{43.4} & \textbf{56.5} & \textbf{74.9} & \textbf{47.6} & \textbf{76.3} & \textbf{87.2} & \textbf{70.5} & \textbf{54.1} & \textbf{81.2} & \underline{40.3} & \textbf{59.0} & \textbf{76.1} & \textbf{50.5} \\
\midrule
\multirow{2}{*}{Method} & \multicolumn{3}{c|}{\textbf{Fungi}} & \multicolumn{3}{c|}{\textbf{Arachnida}} & \multicolumn{3}{c|}{\textbf{Animalia}} & \multicolumn{3}{c||}{\textbf{Mollusca}} & \multicolumn{3}{c}{\textbf{Average}} \\
 & All & Old & New & All & Old & New & All & Old & New & All & Old & New & All & Old & New \\
\midrule
SMILE  & 29.3 & 64.6 & 13.6 & 29.9 & 57.9 & 12.2 & 35.9 & 49.4 & 30.3 & 33.3 & 44.5 & 27.2 & 32.1 & 54.1 & 20.8 \\
PHE  & 31.4 & 67.9 & 15.2 & 37.0 & \underline{75.7} & 12.6 & 40.3 & 55.7 & 31.8 & 39.9 & 65.0 & 26.5 & 37.2 & 66.1 & 21.5 \\
DiffGRE  & - & - & - & \textbf{47.7} & \textbf{76.6} & \underline{29.4} & 43.5 & 63.2 & \underline{35.3} & 42.6 & 62.0 & \underline{32.3} & - & - & - \\
AGE  & \underline{40.0} & 66.1 & \underline{28.5} & 42.7 & 73.7 & 23.3 & \underline{44.1} & 68.3 & 34.2 & 43.0 & \underline{70.0} & 28.7 & \underline{42.5} & 69.5 & \underline{28.7} \\
TALON & 39.1 & \underline{69.1} & 25.8 & 41.2 & 74.1 & 20.5 & 43.5 & \textbf{74.0} & 30.9 & \underline{44.8} & 69.7 & 31.5 & 42.2 & \underline{71.7} & 27.2 \\
\textbf{CRAFT (Ours)} & \textbf{42.8} & \textbf{69.3} & \textbf{31.1} & \underline{46.8} & 73.6 & \textbf{29.9} & \textbf{47.1} & \underline{73.3} & \textbf{36.2} & \textbf{46.7} & \textbf{72.1} & \textbf{33.2} & \textbf{45.9} & \textbf{72.1} & \textbf{32.6} \\
\bottomrule
\end{tabularx}
\normalsize
\caption{Comparison with other SOTA methods. The best results are highlighted in bold, the second-best results are underlined.}
\label{tab:SOTA}
\end{table*}

\paragraph{Datasets.}
We evaluate on eight fine-grained datasets, including
CUB~\cite{CUB}, Stanford Cars~\cite{SCARS},
Oxford-IIIT Pet~\cite{Pet}, and Food-101~\cite{food101}.
We also evaluate on four more
challenging subsets of iNaturalist~\cite{iNaturalist}:
Fungi, Arachnida, Animalia, and Mollusca. Under the standard
OCD protocol~\cite{SMILE}, $50\%$ of the instances from the
known classes form the labeled support set $\mathcal{D}_S$
for training. The remaining known-class instances and all
novel-class instances form the unlabeled query set
$\mathcal{D}_Q$ for on-the-fly evaluation.

\paragraph{Evaluation protocol.}
To measure performance under a stricter criterion, we follow PHE~\cite{PHE} and
score the model with the strict Hungarian assignment:
$\mathrm{ACC}=\frac{1}{|\mathcal{D}_Q|}\sum_{i=1}^{|\mathcal{D}_Q|}
\mathbb{1}\!\left(y_i=\pi(\hat{y}_i)\right),$
where $\hat{y}_i$ is the predicted label, $y_i$ the ground truth, and $\pi$ the
optimal permutation aligning predicted clusters to the ground-truth classes. Robustness to query order is evaluated in Appendix~C.

\paragraph{Implementation details.}
We use CLIP ViT-B/16~\cite{clip} as the backbone, trained with concept
grounding for $50$ epochs and contrastive learning for $10$ epochs
($k_p{=}2$, $k_n{=}16$, $\tau{=}0.1$), selected on a held-out split of
$\mathcal{D}_S$. Following PHE~\cite{PHE}, the inference hyperparameters
$p{=}5$, $\rho{=}0.8$, and $\beta{=}0.9$ are selected on CUB and kept
fixed for all other datasets. Further details and backbone comparisons
(DINO, DINOv2) are provided in Appendices~B and~C.

\subsection{Comparison with State-of-the-Art}

We compare CRAFT with the hash-based methods
SMILE~\cite{SMILE} and PHE~\cite{PHE}, the generation-based
method DiffGRE~\cite{DiffGRE}, the Gaussian-expansion method
AGE~\cite{AGE}, and the test-time adaptation method
TALON~\cite{TALON}. The results are reported in
Tab.~\ref{tab:SOTA}.
On CUB, Stanford Cars, Oxford Pets, and Food101, CRAFT
outperforms TALON by $5.7\%$, $9.5\%$, and $3.8\%$ in
average All, Old, and New acc, respectively. The gain in
New acc is accompanied by stronger Old acc,
showing that improved novel-class discovery does not come
at the expense of known-class recognition. This result also
supports concept activations as stable, discriminative, and
transferable coordinates for both known and novel categories.

The gains persist on the four more challenging iNaturalist
subsets, which exhibit substantial intra-class variation and
subtle inter-class differences. CRAFT improves the average
All and New acc over AGE by $3.4\%$ and $3.9\%$,
respectively, demonstrating its robustness in discovering
visually confusable novel categories.

\subsection{Ablation Study}
\noindent\textbf{Ablation settings.}
For training, BCE denotes concept grounding with the image--concept matrix,
while $\mathcal{L}_{\mathrm{sup}}$ denotes conventional label-defined
supervised contrastive learning. HN (\emph{hard negatives}) selects
concept-similar samples from different classes, whereas HP (\emph{hard positives}) selects
concept-dissimilar samples from the same class. For inference, R$\theta$ introduces a relaxed acceptance
threshold for discovered novel categories, EMA updates their prototypes
online, C$\theta$ uses class-adaptive acceptance thresholds, and LOO removes
self-similarity when estimating these thresholds.

\noindent\textbf{Effect of concept canonicalization.}
As shown in Tab.~\ref{concept_canonicalization}, full canonicalization
substantially compresses the concept vocabulary while improving All and New
accuracy and producing more accurate category-number estimates. Consolidating
redundant and class-specific descriptions therefore yields more reusable
concept coordinates across categories.

\begin{table}[h!]
\centering
\small
\setlength{\tabcolsep}{4pt}  
\begin{tabular}{l|c|ccccc}
\toprule
Dataset & \#Cls & \#Concepts & All & Old & New & Est. \#Cls \\
\midrule
\multirow{2}{*}{CUB} & \multirow{2}{*}{200}
  & 5105 & 46.6 & \textbf{62.5}    & 38.7 & 442 \\
  & & 776  & \textbf{49.2}    & 60.9 & \textbf{43.4}    & 345 \\
\midrule
\multirow{2}{*}{Oxford Pets} & \multirow{2}{*}{37}
  & 2353 & 61.9 & 84.4 & 50.1 & 83 \\
  & & 577  & \textbf{76.3}    & \textbf{87.2}    & \textbf{70.5}    & 49 \\
\bottomrule
\end{tabular}
\normalsize
\caption{Effect of concept canonicalization.}
\label{concept_canonicalization}
\end{table}

\noindent\textbf{Training components.}
As shown in Tab.~\ref{tab:ablation-train}, previous supervised contrastive learning raises All accuracy from 39.9\% to 43.0\% on CUB and
from 37.5\% to 52.7\% on Stanford Cars, but increases the estimated category
numbers to 656 and 517, respectively. This confirms that treating all same-class pairs uniformly is too coarse for fine-grained discovery. Using HN or HP to refine the pair selection in
$\mathcal{L}_{\mathrm{sup}}$ yields complementary benefits: HN improves New acc, reaching 39.4\% and 48.0\%, while HP better preserves Old acc on Stanford Cars. Combining both achieves the best All
acc of 49.2\% and 56.5\%, while reducing the estimated category numbers to 345 and 235.

\begin{table}[h!]
\centering
\small
\setlength{\tabcolsep}{2pt}
\begin{tabular}{cccc | cccc | cccc}
\toprule
\multicolumn{4}{c}{Training Strategy}
& \multicolumn{4}{c}{CUB}
& \multicolumn{4}{c}{SCars} \\
\cmidrule(lr){1-4}\cmidrule(lr){5-8}\cmidrule(lr){9-12}
BCE & $\mathcal{L}_{\mathrm{sup}}$ & HN & HP
& All & Old & New & \#Cls
& All & Old & New & \#Cls \\
\midrule
\checkmark &            &            &            &
39.9 & 52.0 & 33.8 & 120 &
37.5 & 62.9 & 25.2 & 116 \\

\checkmark & \checkmark &            &            &
43.0 & 54.8 & 37.1 & 656 &
52.7 & 68.9 & 44.9 & 517 \\

\checkmark & \checkmark & \checkmark &            &
44.5 & 54.7 & 39.4 & 593 &
54.4 & 67.8 & \textbf{48.0} & 278 \\

\checkmark & \checkmark &            & \checkmark &
42.5 & 53.6 & 36.9 & 641 &
51.9 & 70.6 & 42.9 & 533 \\

\checkmark & \checkmark & \checkmark & \checkmark &
\textbf{49.2} & \textbf{60.9} & \textbf{43.4} & 345 &
\textbf{56.5} & \textbf{74.9} & 47.6 & 235 \\
\bottomrule
\end{tabular}
\normalsize
\caption{Training-stage ablation on CUB and Stanford Cars.}
\label{tab:ablation-train}
\end{table}

\noindent\textbf{Inference components.}
As shown in Tab.~\ref{tab:ablation-infer}, the baseline predicts 513 and 532
categories on CUB and Stanford Cars, indicating severe fragmentation. R$\theta$ reduces these numbers to 272 and 209, while EMA further reduces them
to 200 and 171 and improves All acc to 46.5\% and 54.6\%. C$\theta$ strengthens novel-class discrimination but also creates more categories under its stricter class-wise thresholds. Finally, LOO removes the self-similarity bias in threshold estimation, yielding the best All acc
of 49.2\% and 56.5\%.

\begin{table}[h!]
\centering
\small
\setlength{\tabcolsep}{2pt}
\begin{tabular}{cccc | cccc | cccc}
\toprule
\multicolumn{4}{c}{Components} & \multicolumn{4}{c}{CUB} & \multicolumn{4}{c}{SCars} \\
\cmidrule(lr){1-4}\cmidrule(lr){5-8}\cmidrule(lr){9-12}
R$\theta$ & EMA & C$\theta$ & LOO & All & Old & New & \#Cls & All & Old & New & \#Cls \\
\midrule
           &            &            &            & 44.7 & 62.4 & 35.9 & 513 & 51.6 & 74.9 & 40.4 & 532 \\
\checkmark &            &            &            & 44.2 & 60.8 & 35.9 & 272 & 53.7 & 74.7 & 43.5 & 209 \\
\checkmark & \checkmark &            &            & 46.5 & \textbf{62.8} & 38.3 & 200 & 54.6 & \textbf{76.5} & 44.0 & 171 \\
\checkmark & \checkmark & \checkmark &            & 46.7 & 58.7 & 40.7 & 430 & 55.6 & 72.1 & 47.5 & 266 \\
\checkmark & \checkmark & \checkmark & \checkmark & \textbf{49.2} & 60.9 & \textbf{43.4} & 345 & \textbf{56.5} & 74.9 & \textbf{47.6} & 235 \\
\bottomrule
\end{tabular}
\normalsize
\caption{Inference-stage ablation on CUB and Stanford Cars.}
\label{tab:ablation-infer}
\end{table}

\begin{table}[h!]
\centering
\setlength{\tabcolsep}{3pt}
\small           
\begin{tabular}{l|cccc|cccc}
\toprule
\multirow{2}{*}{Method} & \multicolumn{4}{c}{CUB (C=200)} & \multicolumn{4}{c}{SCars (C=196)} \\
\cmidrule(lr){2-5}
\cmidrule(lr){6-9}
 & \#Cls & All & Old & New & \#Cls & All & Old & New \\
\midrule
SMILE-16bit & 924 & 31.9 & 52.7 & 21.5 & 896 & 27.5 & 52.5 & 15.4 \\
PHE-16bit & 318 & 37.6 & 57.4 & 27.6 & 709 & 31.8 & 65.4 & 15.6 \\
TALON & 153 & \underline{45.5} & \underline{60.7} & \underline{37.8} & 299 & \underline{53.5} & \underline{74.2} & \underline{43.6} \\
\textbf{CRAFT(Ours)} & 345 & \textbf{49.2} & \textbf{60.9} & \textbf{43.4} & 235 & \textbf{56.5} & \textbf{74.9} & \textbf{47.6} \\
\bottomrule
\end{tabular}
\normalsize
\caption{Comparison of estimated category numbers and accuracies on the CUB and Stanford Cars datasets.}
\label{tab:contrast_diff_methods}
\end{table}

\begin{figure*}[ht]
    \centering
    \includegraphics[width=1.0\linewidth]{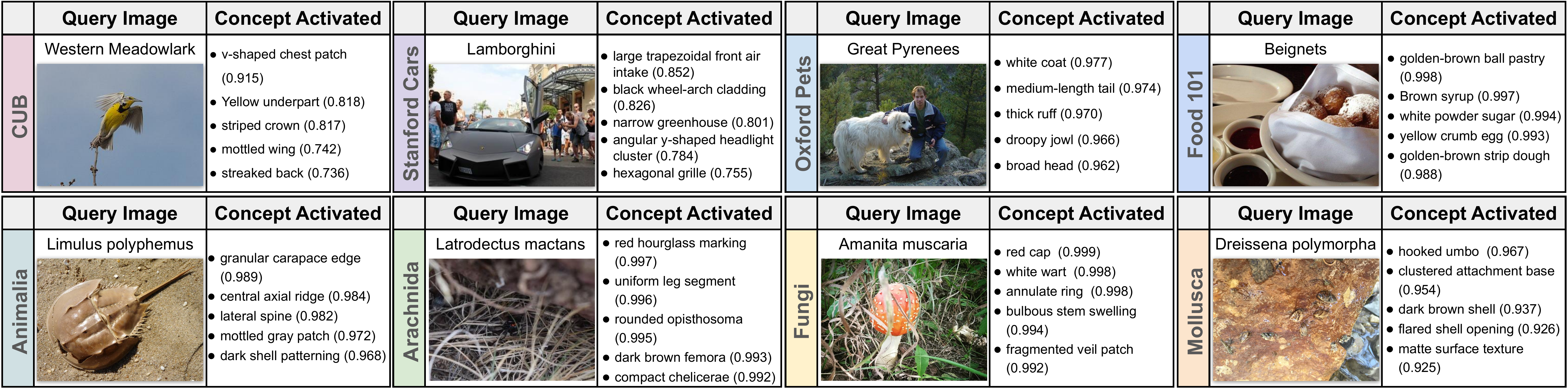}
    \caption{Concept activations under challenging scenarios. The top-5 concepts, ranked by their activation value, across 8 datasets.}
    \label{fig:ConceptActivated}
\end{figure*}

\subsection{Hyper-parameter analysis}
OCD provides no labeled query data for dataset-specific hyperparameter tuning.
We therefore evaluate CRAFT over broad hyperparameter ranges to verify that its gains do not rely on fine-grained tuning.

\begin{figure}[h!]
    \centering
    \includegraphics[width=0.9\linewidth]{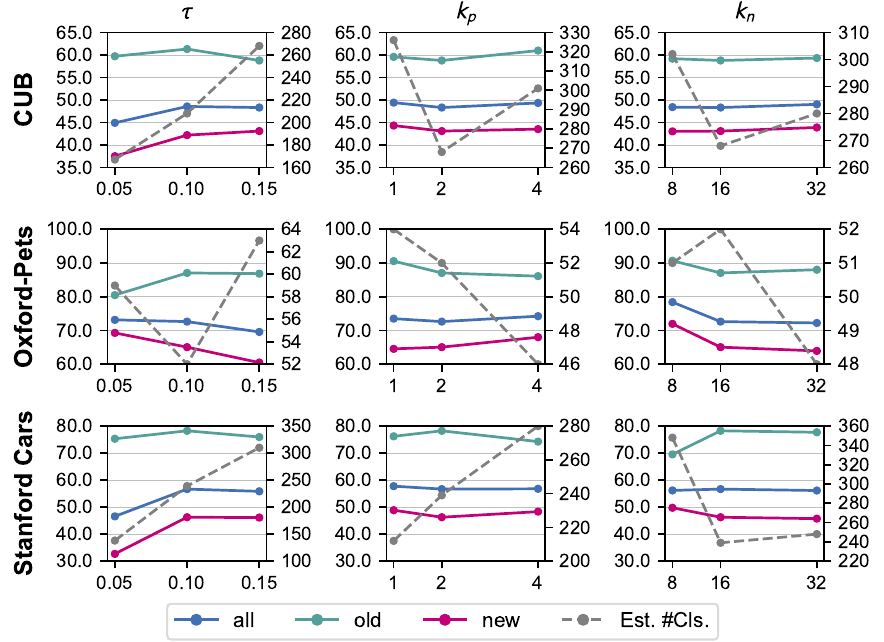}
    \caption{Effect of training hyper-parameters.}
    \label{fig:sweep_supcon_3}
\end{figure}

\paragraph{Training hyperparameters.}
We vary
$\tau$ from $0.05$ to $0.15$, $k_p$ from $1$ to $4$, and $k_n$ from
$8$ to $32$, as shown in Fig.~\ref{fig:sweep_supcon_3}. Performance changes
only mildly with $k_p$, indicating that a small hard-positive neighborhood is
sufficient to connect dispersed same-class samples. Increasing $\tau$ tends
to produce more estimated categories without consistent acc gains,
suggesting weakened intra-class compactness. A moderate $k_n$ improves
category separation, whereas a larger value provides limited benefit and
reduces New acc by over-separating visually similar samples.

\begin{figure}[h!]
    \centering
    \includegraphics[width=0.9\linewidth]{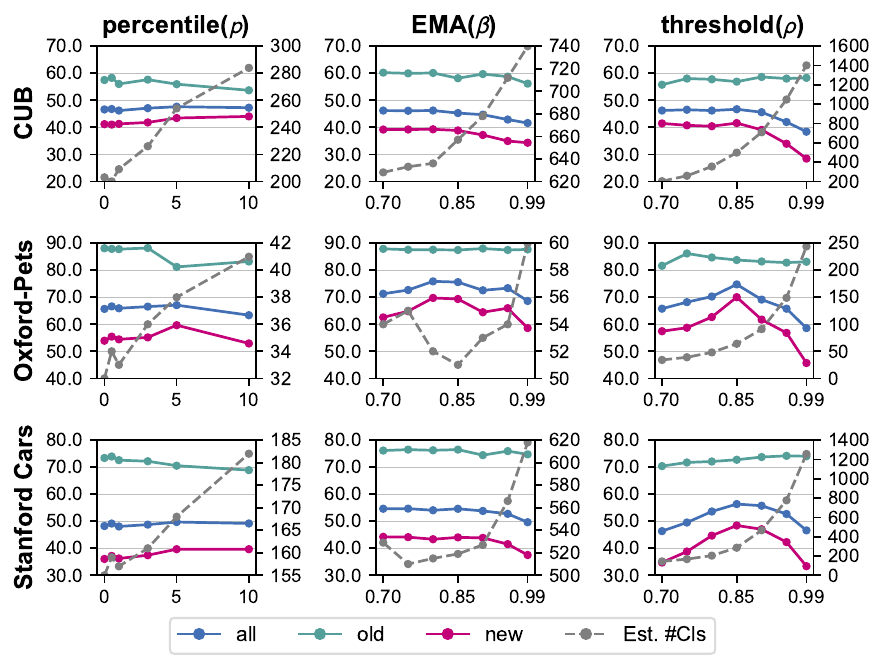}
    \caption{Effect of inference hyper-parameters.}
    \label{fig:sweep_infer_3}
\end{figure}

\paragraph{Inference hyperparameters.}
As shown in Fig.~\ref{fig:sweep_infer_3}, CRAFT remains stable within
reasonable ranges of $p\in[0,10]$, $\beta\in[0.70,0.99]$, and $\rho\in[0.70,0.99]$.
Moderate thresholds balance category reuse and separation, whereas overly
large $p$ or $\rho$ creates redundant categories. Similarly, performance
degrades only when $\beta$ approaches one, as novel prototypes adapt too
slowly to intra-class variation. These results reveal clear stable regions. Results on five
additional datasets are provided in Appendix~C.
\begin{figure}
    \centering
    \includegraphics[width=0.9\linewidth]{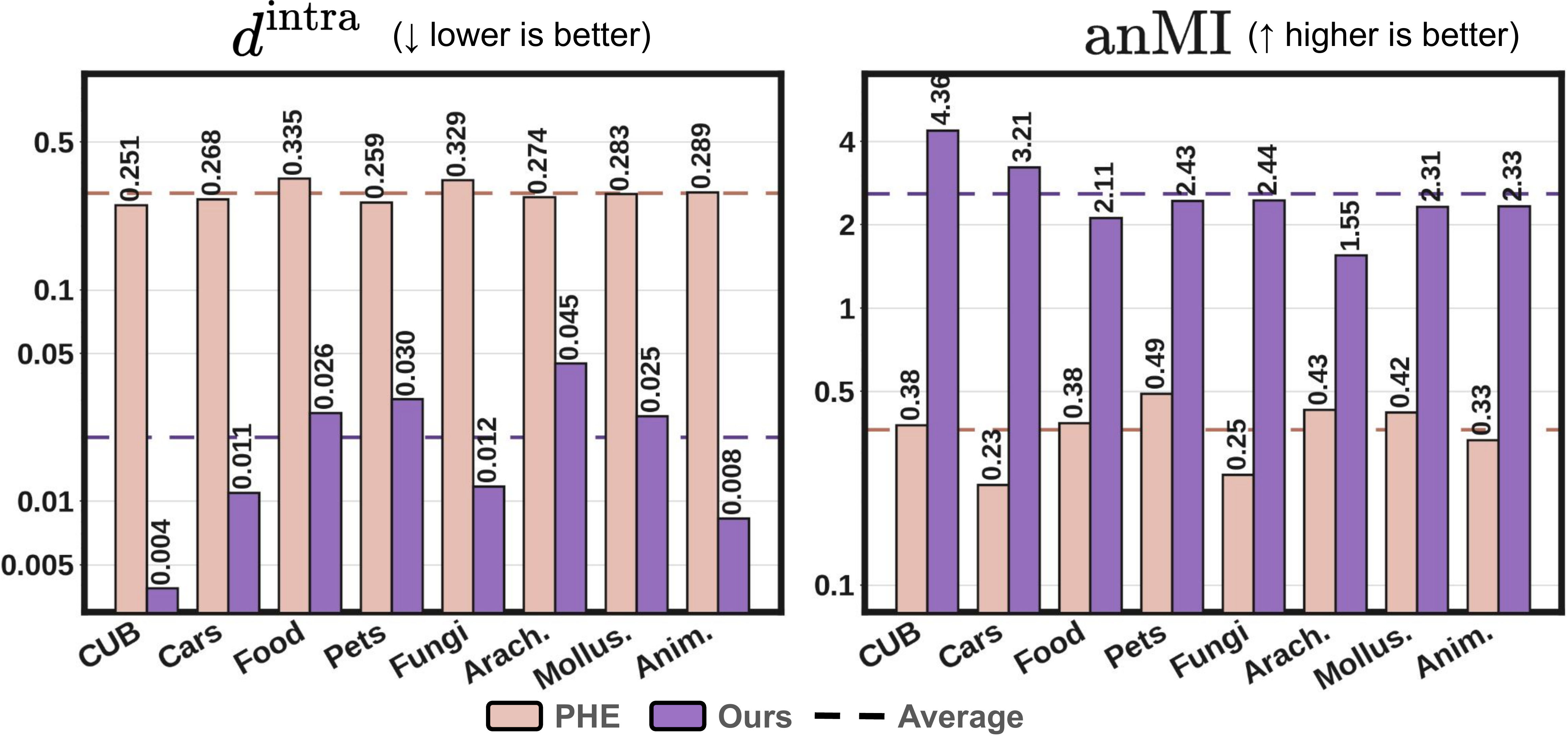}
    \caption{Stability and discriminability.}
    \label{fig:rep_quality}
\end{figure}

\noindent\textbf{Computational efficiency.}
Tab.~\ref{tab:efficiency_main} compares total inference latency with the
latency incurred by online category matching and prototype/hash updates.
Despite operating in dataset-specific concept spaces ranging from 577 to
3,198 dimensions, CRAFT requires only $0.048$--$0.110$ ms per online decision
across the four datasets.
Full efficiency analyses are provided in Appendix~D.

\begin{table}[t]
\small
\centering
\begin{tabular}{l|cc|cc}
\toprule
\multirow[c]{2}{*}{Dataset}
& \multicolumn{2}{c|}{Total latency (ms)}
& \multicolumn{2}{c}{Decision latency (ms)} \\
\cmidrule(lr){2-3}\cmidrule(lr){4-5}
& PHE & CRAFT & PHE & CRAFT \\
\midrule
CUB     & 4.03 & 3.57 & 0.169 & 0.069 \\
SCars   & 4.03 & 3.74 & 0.183 & 0.110 \\
Food101 & 3.98 & 3.63 & 0.089 & 0.094 \\
Pets    & 3.89 & 3.67 & 0.015 & 0.048 \\
\bottomrule
\end{tabular}
\normalsize
\caption{Online inference latency on four datasets.}
\label{tab:efficiency_main}
\end{table}

\subsection{How Concept Coordinates Improve Discovery}
\label{sec:rep_quality}

\noindent\textbf{Concepts improve stability and discriminability.}
As discussed in Sec.~\ref{sec:motivation}, reliable category identities should
be stable within categories and discriminative across dimensions.
Since PHE already produces binary hash codes, we binarize CRAFT's
continuous concept activations at $0.5$ before computing the two metrics.
We evaluate $d^{\mathrm{intra}}$ and $\mathrm{anMI}$ on the novel-class splits
of all eight datasets (Fig.~\ref{fig:rep_quality}).
Compared with PHE, CRAFT reduces the average $d^{\mathrm{intra}}$ from $0.286$
to $0.020$ and increases $\mathrm{anMI}$ from $0.36$ to $2.59$
activation-normalized bits, demonstrating that concept activations provide
more stable and informative category identities than hash codes.

\noindent\textbf{Are concepts robust?}
Fig.~\ref{fig:ConceptActivated} visualizes concept activations under substantial intra-class variation, background clutter, camouflage, and occlusion. Across these challenging cases, samples from the same category retain shared discriminative concepts, while different categories preserve distinct activation patterns. This suggests that CRAFT relies on reusable visual attributes rather than incidental appearance cues. Since all examples come from novel classes, the learned concepts also transfer beyond the
categories observed during training. Additional visualizations are provided in Appendix~E.

\noindent\textbf{Do concepts form coherent categories?}
As shown in Tab.~\ref{tab:contrast_diff_methods}, CRAFT achieves the best All and New acc on both datasets. On Cars, it predicts 235 categories for 196 ground-truth classes, the closest estimate among all methods. On CUB, it predicts 345 categories for 200 classes despite the best accuracy, indicating residual fragmentation under large intra-class variation. These results show
that concept coordinates improve online category formation, although difficult classes may still be over-split. Full category-count comparisons are provided in Appendix~C.

\section{Conclusion}
\label{sec:conclusion}

We revisit the reliability of hash codes as online category
identities in OCD. Using $d^{\mathrm{intra}}$ and $\mathrm{anMI}$, we show
that hash dimensions lack stable and discriminative visual grounding. We
therefore propose CRAFT, which represents category identity as an activation
pattern over explicit visual concepts and uses this concept structure to mine
informative hard pairs for contrastive learning. Experiments on eight datasets demonstrate consistent improvements over prior methods.

\bibliography{aaai2027}

\clearpage
\renewcommand{\dbltopfraction}{0.9}      
\renewcommand{\dblfloatpagefraction}{0.7} 
\renewcommand{\topfraction}{0.9}
\renewcommand{\bottomfraction}{0.9}
\renewcommand{\textfraction}{0.07}
\renewcommand{\floatpagefraction}{0.7}
\setcounter{dbltopnumber}{1}
\setcounter{secnumdepth}{2}
\twocolumn[{\centering\LARGE\bfseries Supplementary Material\par\vspace{1.5em}}]
\appendix

\section{Related Work}
\label{app:related}

\subsection{Category Discovery}

\textbf{Novel Category Discovery (NCD)}, first formalized by DTC~\cite{NCD}, aims to
cluster unlabeled images of unseen classes by transferring knowledge from a
disjoint labeled set. UNO~\cite{UNO} unifies labeled and unlabeled learning
under a single classification objective, and NCL~\cite{NCLNCD} sharpens feature
discriminability through neighborhood contrast. \emph{However}, NCD assumes that
the unlabeled data contain \emph{only} novel classes, an assumption rarely met
in practice. 

To relax this restriction, \textbf{Generalized Category Discovery
(GCD)}~\cite{GCD} allows the unlabeled set to mix known and novel categories, and
SimGCD~\cite{SimGCD} shows that a carefully regularized parametric classifier
already forms a strong baseline. A rich line of work then refines this setting:
DCCL~\cite{DCCL} alternates between mining visual concepts and learning their
representations, SPTNet~\cite{SPTNet} adds spatial prompt tuning,
ProtoGCD~\cite{ProtoGCD} learns unbiased prototypes, DebGCD~\cite{DebGCD}
introduces distribution-guided debiasing, AFGCD~\cite{AFGCD} and
ConGCD~\cite{ConGCD} diagnose and reorganize attention, MOS~\cite{MOS} models
object--scene associations, HyperCD~\cite{HyperCD} embeds categories in
hyperbolic space, and EAGC~\cite{EAGC} coordinates entangled gradients, while
LegoGCD~\cite{LegoGCD}, CMS~\cite{CMS}, and SEAL~\cite{Seal} guard against
forgetting known classes. A parallel effort targets the fine-grained regime
through self-expertise~\cite{SelEx} and part-level cues~\cite{APL,PartCo},
and multi-modal variants inject textual or contextual knowledge into the visual
representation~\cite{GET,TextGCD,Contextuality,DemocratizingFG}; incremental
formulations~\cite{IGCD} further extend discovery across a growing label space.
\emph{Yet} these methods are typically formulated with access to the full
unlabeled pool and determine assignments in an \emph{offline, batchwise}
setting. This assumption does not hold in streaming deployment, where each
arriving sample must be labeled immediately and irrevocably.

Du et al.~\cite{SMILE} address this gap by introducing
\textbf{On-the-Fly Category Discovery (OCD)}, which demands an instant, irrevocable
decision for every incoming sample. SMILE encodes each image as a sparse binary hash using instance-level contrastive learning, with the aim that images from the same category share a common code. \emph{However}, such hash signatures are highly
sensitive in fine-grained settings. To mitigate this, PHE~\cite{PHE} encodes
category prototypes into well-separated hash centers and represents each
category by a Hamming ball, AGE~\cite{AGE} models the density of each class to
curb the severe over-estimation of category counts, Yang et
al.~\cite{ADHL} learn assignment-driven hashes in a hyper-semantic
space, and DiffGRE~\cite{DiffGRE} synthesizes novel samples to refine
boundaries; more recent work turns to online test-time
adaptation~\cite{TALON} and hash-free category creation~\cite{LTC}.
Nonetheless, the hash-based methods in this line still encode category identity
in a hash space whose dimensions lack explicit semantic meaning. As our analysis
shows, their category representations become unstable across samples from the
same class, and individual bits carry limited discriminative information. CRAFT
departs from this line by grounding category identity in a shared space of
\emph{visual concepts} rather than arbitrary binary codes.

\subsection{Concept-Based Representation Learning}

Concept Bottleneck Models (CBMs)~\cite{CBM} route prediction through a layer of
human-interpretable concepts, but originally rely on costly manual concept
annotation. To remove this cost, language-guided variants leverage language supervision for candidate concepts: PCBM~\cite{PCBM} builds a post-hoc concept
basis, LF-CBM~\cite{LFCBM} constructs label-free bottlenecks, LaBo~\cite{Labo}
and LM4CV~\cite{LM4CV} select descriptive concepts for classification, and
VLG-CBM~\cite{VLG-CBM} additionally grounds concepts with vision--language
supervision. Concept-level reasoning has recently entered category discovery as
well---ATCG~\cite{LLH} and MGCE~\cite{MGCE} organize analogical and
multi-granularity concept experts, and DemocratizingFG~\cite{DemocratizingFG}
mines LLM-derived concepts for fine-grained recognition. \emph{However}, many language-guided CBMs either derive their concepts from
class names or textual descriptions alone---and therefore \emph{do not observe
individual images}---or rely on post-hoc grounding that provides unreliable
concept supervision, so the
resulting class-level concepts cannot indicate which concepts are actually
present in a given sample. Moreover, a bottleneck trained for class
discrimination may take a shortcut, leaking class identity through implicit
co-activation patterns rather than faithfully encoding concept
presence~\cite{PPBCL,CBMI}. CRAFT addresses both issues: it constructs an
\emph{image-grounded} concept matrix from per-image vision--language extraction
and adopts a two-stage scheme that first grounds concept semantics and only then
refines category boundaries, helping preserve the semantic stability of the
concept coordinates during discriminative learning.

\section{Implementation Details}
\label{app:implementation}

\subsection{Concept Construction Pipeline and Prompts}
\label{app:prompts}

This section documents the complete construction of the supervision matrix
$\mathbf{O}$, including the model calls, deterministic processing,
and quality controls. This procedure is performed only on the labeled support
images. Qwen3-VL-235B extracts image-grounded concept phrases, and
GPT-5.5 disentangles and canonicalizes them; neither model is used during
CRAFT training or online inference. We version the prompt templates, dataset
configurations, and taxonomy files with the generation code, and log the model
identifier, prompt hash, decoding parameters, and failures for every run.

\subsubsection{Concept Construction Procedure}
\label{app:prompt:procedure}

For every support image, we make one Qwen3-VL-235B call with the image, its
class name, and its parent category. The class name supplies taxonomic context
for selecting discriminative visual traits, but the prompt explicitly prohibits
returning category names. We request up to ten concepts per image for all datasets. Images are supplied once at their stored resolution as base64 data URIs. If an image exceeds the provider
request limit, the failed request is retried using an RGB JPEG whose longest
side is 1,280 pixels (quality 90); this fallback is recorded in the run log.

All VLM and LLM calls use greedy decoding (\texttt{temperature=0}). The VLM
completion limit is 512 tokens; normalization calls use structured JSON outputs
and completion limits sufficient for their input chunks. We use a 120-second
timeout and retry transient API failures at most five times with exponential
backoff. An empty list, malformed structured output, or non-English concept
text is retried up to three times; persistent failures are logged and left
unfinished, rather than silently imputed, so a resumed run reprocesses exactly
those items. Each successful VLM response is stored verbatim with the image
index, class, path, and parsed bullet list. Parser improvements or downstream
normalization can therefore be rerun without recalling the VLM.

We next lowercase, standardize whitespace and punctuation, singularize tokens,
and merge only exact strings within a class; this deterministic inverted index
also retains every phrase's source image indices. GPT-5.5 then performs
three bounded, resumable operations: (i) it splits a phrase into atomic
part--dimension--value descriptions; (ii) it merges semantically equivalent
atoms within a class; and (iii) it pools the surviving atoms across classes and
merges only within a shared (part, dimension) bucket. The first two stages are
class-wise and the last is bucket-wise; inputs larger than 150 entries are
chunked to avoid truncation. Strict JSON schemas link every edit and merge group
to its input IDs. Applying the returned groups is deterministic and unions the
source image indices, yielding the global vocabulary $\mathcal{C}$ and binary
matrix $\mathbf{O}$.

For example, a raw phrase such as \textit{black beak with pale tip} is atomized
as \texttt{black beak} and \texttt{pale beak tip}. Conversely, alternatives
such as \texttt{orange underpart} and \texttt{orange chest} are assigned one
canonical concept only when their region, dimension, and value pass the
taxonomy-guided merge rules. The raw VLM text, raw JSON normalization responses,
final canonical text, and source image IDs are retained, making every column of
$\mathbf{O}$ traceable to its originating images.

\subsubsection{VLM Concept Generation}
\label{app:prompt:vlm}

For each labeled image, a VLM is queried with the following prompt. Placeholders \texttt{\{class\_name\}}, \texttt{\{parent\_class\}}, and \texttt{\{n\_attrs\}} are substituted at runtime.
The model is instructed to produce a bullet list of \(n_{\text{attrs}}\) visible physical concepts, with each line containing exactly one body part and one concrete visual value.

\begin{lstlisting}
You are looking at a photo of a {class_name}, a type of {parent_class}.

List exactly {n_attrs} visible features of THIS photo that distinguish it
from other {parent_class}. Cover these dimensions roughly evenly (>=1 each
where present): color, body part, shape, texture, pattern/marking. If a
dimension is absent, give its line to a more distinctive one -- never pad.

Each line = ONE part + ONE concrete attribute value, prefixed with "- ".
It must still read correctly if you delete the dimension noun.
  GOOD: "- yellow head"   "- pointed beak"   "- white wing patch"
  BAD:  "- pointed beak shape"     (redundant dimension noun)
  BAD:  "- streamlined body with curved tail"  (two attributes)
  BAD:  "- bright red breast"      (intensity word)
  BAD:  "- visible leg structure"  (no real value)
  BAD:  "- no crest"               (negation)

Rules:
- One part, one value per line. No "and"/"with"/commas joining properties.
  Multi-word values are fine if they form a single value ("dark brown",
  "white wing bar").
- Concrete values only -- no bare dimension nouns, no "visible X".
- No intensity words (bright, glossy, sharp), no part-to-part relations,
  no negations, no function or behavior.
- Permanent physical traits only. No background, no lighting, no pose,
  no habitat.
- Do not name the category. Skip occluded parts.
\end{lstlisting}

\subsubsection{Atomization}
\label{app:prompt:atomize}

After per-image VLM generation, concepts are indexed per class and
deduplicated by exact string matching. The following prompt rewrites each remaining concept into one or more atomic concept strings.
Each input line is formatted as \texttt{[id] text}. The model returns
structured JSON with \texttt{atoms} and \texttt{dropped} arrays.

\begin{lstlisting}
You are normalizing visual attribute descriptions for a "{parent_class}"
image. Each input line describes one observation but may bundle multiple
atomic features.

Your job: rewrite each line into ZERO OR MORE atomic attribute strings.

An atomic attribute is:
  - One body part (or one named sub-region of one part)
  - One feature dimension
  - Any number of consistent values on that dimension

FEATURE DIMENSIONS
  color   -- black, white, brown, dark, pale, mottled, rufous, ...
  shape   -- long, short, narrow, wide, rounded, pointed, hooked, ...
  texture -- smooth, glossy, downy, webbed, scaly, bare, ...
  pattern -- striped, streaked, spotted, barred, uniform, plain, ...

REWRITE RULES

1. SPLIT when the line contains MORE THAN ONE part:
   "dark brown head and neck"          -> ["dark brown head","dark brown neck"]
   "black beak with pale tip"          -> ["black beak","pale beak tip"]
   "rounded wing with white leading edge"
                    -> ["rounded wing","white wing leading edge"]

2. SPLIT when the line contains MORE THAN ONE dimension on the same part:
   "uniform dark wingtip" -> ["uniform wingtip","dark wingtip"]
   "smooth black bill"    -> ["smooth bill","black bill"]

3. KEEP as one atom when multiple words describe the SAME dimension:
   "long narrow wingtip" stays as one atom  (both = shape)
   "dark brown head"     stays as one atom  (both = color)

4. STRIP forbidden modifiers; keep the rest if a valid atom remains:
   - Visibility / occlusion:  "partially visible", "barely visible"
   - Position vs other parts: "beneath body", "above water"
   - Behavioral / functional: "used for grasping", "spread for flight"
   - Bare existence / absence: "has a beak", "no streaks", "lacks crest"

5. DROP entirely when after stripping nothing remains.

6. CANONICALIZE anatomical synonyms:
   bill -> beak,  plumage -> feathers,  breast -> chest

OUTPUT - JSON only:
{"atoms":   [{"from_id": <int>, "text": "<atomic string>"}, ...],
 "dropped": [{"from_id": <int>, "reason": "<short reason>"}]}

INPUT (list of "[id] text"):
{attr_list}
\end{lstlisting}

\subsubsection{Intra-class Deduplication}
\label{app:prompt:intra}

For each class, atomic concepts indexed by class-local integer IDs are sent to an LLM that groups semantically equivalent concepts. Only groups containing at least two IDs are returned; singleton concepts are retained implicitly. The model must not merge
concepts that differ in region, dimension, or value.

\begin{lstlisting}
You are deduplicating atomic visual attributes for the class "{parent_class}".
Each input is "[id] text". Group ids that describe the SAME visual feature.

TARGET: After merging, a class should retain ~30 canonical attributes.
When unsure about REGION equivalence -> MERGE.
When unsure about VALUE equivalence  -> DO NOT MERGE.

TAXONOMY (authoritative reference):
{taxonomy}

A group is VALID only if every pair (i, j) satisfies ALL of:

(A) SAME REGION
    Anatomically equivalent per taxonomy.part_equivalences, OR sub-region
    absorbed per sub_region_rules.absorb_into_parent_when_same_value.
    Terms in always_keep_separate_from_parent NEVER merge with parent.

(B) SAME DIMENSION (color / shape / pattern / texture / size)
    Never cross dimensions. "dark"/"pale"/"rich" are still color.

(C) SAME VALUE
    Color: same taxonomy.color_families bucket -> MAY merge;
           different buckets -> NEVER merge.
    Shape: same taxonomy.shape_synonyms row -> MAY merge;
           pair in taxonomy.shape_opposites -> NEVER merge.
    Pattern: same rule with pattern_synonyms / pattern_opposites.

NEVER-MERGE: "dark brown tail"+"dark gray body" (part AND color differ);
"white head"+"white face" (different regions); "mottled back"+"mottled wing".

OUTPUT -- JSON only:
{"groups": [[<id>, <id>, ...], ...]}
Groups need >=2 ids; singletons omitted; each id appears at most once.

INPUT (list of "[id] text"):
{attr_list}
\end{lstlisting}

\subsubsection{Inter-class Deduplication}
\label{app:prompt:inter}

After intra-class merging, all canonical concepts are pooled globally. Concepts are grouped by (part, dimension) using the domain taxonomy, and each resulting bucket is processed independently by an LLM for cross-class deduplication. A key constraint is that the model must not rely on species-level knowledge to merge descriptions whose equivalence is not supported by the concept text itself.

\begin{lstlisting}
You are deduplicating atomic visual attributes from a POOL collected across
MULTIPLE classes. Each input is "[id] text". Group ids that describe the
SAME visual feature, regardless of which class they came from.

TARGET: Same philosophy as intra-class -- merge when unsure about REGION;
do NOT merge when unsure about VALUE. Expect ~30-50% pool reduction.

TAXONOMY (authoritative reference):
{taxonomy}

A group is VALID only if every pair (i, j) satisfies ALL of:

(A) SAME REGION
    Anatomically equivalent per taxonomy.part_equivalences, OR sub-region
    absorbed per sub_region_rules.absorb_into_parent_when_same_value.
    Terms in always_keep_separate_from_parent NEVER merge with parent.

(B) SAME DIMENSION (color / shape / pattern / texture / size)
    Never cross dimensions. "dark"/"pale"/"rich" are still color.

(C) SAME VALUE
    Color: same taxonomy.color_families bucket -> MAY merge.
    Shape: same taxonomy.shape_synonyms row -> MAY merge.
    Pattern: same rule with pattern_synonyms / pattern_opposites.

CRITICAL -- DO NOT use species knowledge to merge.
The pool spans many species. Judge equivalence ONLY from the attribute
text and the taxonomy. Do not assume "this species typically has X color"
to bridge descriptions that the text itself does not justify.

OUTPUT -- JSON only:
{"groups": [[<id>, <id>, ...], ...]}
Groups need >=2 ids; singletons omitted; each id appears at most once.

INPUT (list of "[id] text"):
{attr_list}
\end{lstlisting}

\subsubsection{Cost, Scale, and Reproducibility}
\label{app:prompt:cost}

Concept construction is performed once, offline, on the labeled support set.
It is therefore a fixed preprocessing cost: CRAFT makes no VLM or LLM calls
during training or online inference. Tab.~\ref{tab:concept_cost} reports the
automated concept-construction calls and the resulting vocabulary size for each
dataset. The VLM is queried once per support image, so extraction scales linearly
with the fixed support set. In contrast, LLM normalization is \emph{batched by
class and by (part, dimension) bucket}, rather than performed per image. Across the eight
support sets, the pipeline issues $3.1{\times}10^{4}$ VLM calls and
$1.9{\times}10^{3}$ LLM calls.

We use greedy decoding and log the model identifier, prompt hash, decoding
parameters, and raw response for every call. Transient API errors are retried
up to five times, and empty or malformed structured outputs up to three times. Unresolved outputs
are retained as unfinished jobs for resumption rather than imputed. No such
failure remained in the final runs: every support image has a parsed concept
set in $\mathbf{O}$ (Tab.~\ref{tab:concept_cost}). The identical pipeline is
applied to all eight datasets without dataset-specific stages.

\begin{table}[t]
\centering
\setlength{\tabcolsep}{2.3pt}
\small
\begin{tabular}{l|c c c c c c c}
\toprule
\textbf{Dataset} & \textbf{\#Cls} & \textbf{VLM} & \textbf{LLM} & \textbf{Atom.} & \textbf{Intra} & \textbf{Inter} & \textbf{Fail.} \\
\midrule
CUB            & 100 & 1{,}498  & 310 &  5{,}105 &  3{,}887 & 776     & 12 \\
Stanford Cars  &  98 & 2{,}000  & 451 & 13{,}451 &  9{,}775 & 2{,}200 & 18 \\
Oxford Pets    &  19 &   942    & 134 &  2{,}353 &  1{,}634 & 577     & 11 \\
Food-101       &  51 & 19{,}489 &  156 & 36{,}851 & 14{,}586 & 3{,}198 & 73 \\
Animalia       &  39 & 1{,}492  & 238 &  5{,}655 &  3{,}336 & 1{,}900 & 21 \\
Arachnida      &  28 & 1{,}660  & 120 &  3{,}721 &  2{,}092 & 808     & 8 \\
Fungi          &  61 & 1{,}786  & 252 &  7{,}248 &  4{,}526 & 2{,}131 & 15 \\
Mollusca       &  47 & 2{,}417  & 236 &  8{,}226 &  5{,}316 & 2{,}285 & 11 \\
\midrule
Total & 443 & 31{,}284 & 1{,}897 & --- & --- & --- & 169 \\
\bottomrule
\end{tabular}
\normalsize
\caption{Concept-construction cost and scale per dataset. VLM calls
equal the number of labeled support images; LLM normalization calls are batched
per class and per (part, dimension) bucket. Atom.\ and Intra
are the numbers of concept mentions (image--concept assignments) after
atomization plus mechanical string deduplication and after intra-class
deduplication, respectively; Inter is the final vocabulary size after
inter-class deduplication (the number of columns in $\mathbf{O}$). ``Fail.''\ is the number of retryable API
failures that were retried to success.}
\label{tab:concept_cost}
\end{table}

\subsubsection{Human Review and Prompt Iteration}
\label{app:prompt:qa}

Because $\mathbf{O}$ is a supervision target rather than an auxiliary captioning
artifact, we audit it before training. The audit addresses two failure modes:
(i)~\textbf{image--concept correspondence}---whether a concept is visible in
the images that activate it, verified using retained per-concept source-image
IDs; and (ii)~\textbf{merge correctness}---whether deduplication is neither too
conservative (one concept split across several columns) nor too aggressive
(distinct concepts merged). We reviewed every canonical concept and
its source phrases, resolving questionable cases by inspecting the source image
and retained provenance. The audit uses only support images and the
support-set taxonomy; it never accesses query or test images or introduces class
labels beyond that taxonomy.

\paragraph{Taxonomy construction.}
For each dataset, before processing the full support set, we randomly sample
ten support classes and run the extraction and deduplication pipeline on their
images. We inspect the salient failure cases in these pilot runs to identify
ambiguous part names, value synonyms, and unsafe merges. Based on these cases,
GPT-5.5 generates a dataset-specific taxonomy containing part equivalences,
value-synonym groups, and explicit non-merge rules. The taxonomy constrains
canonicalization only; it provides neither image-level labels nor additional
class supervision.

\paragraph{Prompt iteration.}
Take CUB as an example, early runs exposed two systematic issues.
\emph{During extraction}, the VLM bundled multiple concepts into one line
(\textit{``dark brown head and neck''}, \textit{``black beak with pale tip''})
and injected non-permanent or intensity language (\textit{``bright red breast''},
\textit{``visible leg structure''}), none of which can serve as a single binary
coordinate. We addressed this through the explicit \textsc{good}/\textsc{bad}
examples and the ``one part, one value; still reads correctly if the dimension
noun is deleted'' constraint in Appendix~\ref{app:prompt:vlm}, together with the
\textsc{split} rules in Appendix~\ref{app:prompt:atomize}. \emph{During
deduplication}, merging was initially too conservative: color-family and
sub-region equivalences went unrecognized, leaving the same concept in several
columns (e.g.\ \textit{orange underpart} and \textit{orange chest}). We added a
domain taxonomy (\texttt{color\_families}, \texttt{shape\_synonyms}, and
\texttt{part\_equivalences}) and the asymmetric rule ``when unsure about region,
merge; when unsure about value, do not.''

\subsection{Inference Algorithm}
\label{app:inference}

Algorithm~\ref{alg:inference} summarizes the complete online inference procedure. The model remains frozen throughout inference; only the prototype bank is expanded to accommodate newly discovered classes. Per-class thresholds $\theta_c$ are calibrated using leave-one-out (LOO) evaluation on the support set, with each threshold defined as the $p$-th percentile of the intra-class cosine similarity distribution. The threshold for a newly discovered class is set to the median of ${\theta_c}$ scaled by $\rho\in(0,1)$.

\begin{algorithm}[h!]
\caption{Online Inference}
\label{alg:inference}
\textbf{Input}: query stream $\{x_i\}$; frozen model $f$;
known prototypes $\mathbf{P}_\text{known}$; thresholds $\boldsymbol{\theta}$,
$\theta_\text{new}$; EMA momentum $\beta$\\
\textbf{Output}: prediction $\hat{y}_i$ for each query
\begin{algorithmic}[1]
\STATE Build $\mathbf{P}_\text{known}$: per-class $\ell_2$-normalised mean of support activations
\STATE LOO calibration: $\theta_c \!\leftarrow\! \text{pct}_p\!\left(\cos(\tilde{a}_j,\mu_c^{-j})\right)_{j\in I_c}$
\STATE $\theta_\text{new} \leftarrow \rho\cdot\text{median}(\boldsymbol{\theta})$;\quad
       $n_\text{new}\!\leftarrow\!0$;\quad bank $\mathbf{P}_\text{new}\!\leftarrow\!\emptyset$
\FOR{each query $x_i$}
  \STATE $\tilde{a}_i \leftarrow \ell_2\text{-norm}\!\left(\sigma(f(x_i))\right)$
  \STATE $\mathcal{S} \leftarrow \{(c,\,\tilde{a}_i^\top\mu_c)\}_{c=1}^{n_k}
         \cup \{(n_k{+}k,\,\tilde{a}_i^\top\mu^\text{new}_k)\}_{k=1}^{n_\text{new}}$
  \STATE $\mathcal{A} \leftarrow \{(c,s) \in \mathcal{S} : s \ge \theta_c\}$, with $\theta_c{=}\theta_\text{new}$ for $c>n_k$
  \IF{$\mathcal{A} \neq \emptyset$}
    \STATE $\hat{y}_i \leftarrow \arg\max_{(c,s)\in\mathcal{A}} s$
    \IF{$\hat{y}_i > n_k$}
      \STATE $k \leftarrow \hat{y}_i - n_k$;\quad
             $\mu^\text{new}_k \leftarrow
             \ell_2\text{-norm}(\beta\,\mu^\text{new}_k + (1{-}\beta)\,\tilde{a}_i)$
    \ENDIF
  \ELSE
    \STATE $n_\text{new}\mathrel{+}=1$;\quad
           $\mu^\text{new}_{n_\text{new}}\leftarrow\tilde{a}_i$;\quad
           $\hat{y}_i\leftarrow n_k+n_\text{new}$
  \ENDIF
\ENDFOR
\end{algorithmic}
\end{algorithm}

\subsection{Training Details}
\label{app:training}

\subsubsection{Backbone and Architecture}

We use CLIP ViT-B/16 as the visual encoder. The backbone is initialized from the pretrained model and fine-tuned only in the last transformer block, the final layer normalization layer, and the projection layer, while all remaining parameters remain frozen. A single linear Concept Bottleneck Layer (CBL) maps the 512-dimensional CLIP embedding to $L$ concept logits, where $L$ denotes the number of canonicalized concepts in the dataset.

\subsubsection{Two-Phase Training}

Training proceeds in two sequential phases.

\textbf{Phase~1 -- BCE.}
The CBL and the unfrozen ViT layers are trained jointly for 50 epochs
with a weighted BCE loss against the binary concept
matrix~$\mathbf{O}$.

\textbf{Phase~2 -- SupCon fine-tuning.}
The CBL is frozen; the unfrozen ViT layers are fine-tuned for 10 epochs
with a concept-guided hard-sample contrastive loss.
Hard negatives ($k_n$ per anchor) are the most concept-similar
instances from different classes; hard positives ($k_p$ per anchor) are
the least concept-similar instances from the same class.
Concept similarity is computed from the \emph{fixed} ground-truth
concept vectors, so hard-pair selection remains stable across training.

\subsubsection{Hyperparameters}

Tab.~\ref{tab:hyperparams} lists the training hyperparameters shared across
datasets. Following PHE~\cite{PHE}, the inference settings $(p,\beta,\rho)$ and
SupCon settings $(\tau,k_p,k_n)$ are selected on CUB and on a held-out split of $\mathcal{D}_S$. Appendix~\ref{app:sweeps} reports sensitivity around
these settings on the additional datasets.

\begin{table}[t]
\centering
\begin{tabular}{lc}
  \toprule
  Hyperparameter & Value \\
  \midrule
  Backbone & CLIP ViT-B/16 \\
  Fine-tuned layers & last block $+$ ln\_post $+$ proj \\
  CBL & linear, $512 \to L$ \\
  Optimizer & AdamW \\
  ViT learning rate & $1\times10^{-4}$ \\
  CBL learning rate & $1\times10^{-3}$ \\
  Weight decay & $1\times10^{-4}$ \\
  LR schedule & Cosine \\
  Warmup epochs & 5 \\
  Phase~1 epochs (BCE) & 50 \\
  Phase~2 epochs (SupCon) & 10 \\
  Batch size & 256 \\
  Random seed & 1028 \\
  \midrule
  Temperature $\tau$ & 0.1 \\
  Hard positives $k_p$ & 2 \\
  Hard negatives $k_n$ & 16 \\
  \midrule
  Threshold percentile $p$ & 5 \\
  Novel-class threshold factor $\rho$ & 0.8 \\
  EMA momentum $\beta$ & 0.9 \\
  \bottomrule
\end{tabular}
\caption{Hyperparameters List.}
\label{tab:hyperparams}
\end{table}

\section{Additional Experiment Results and Analysis}
\label{app:additional_experiments}

\subsection{Full Estimated Class Count Comparison}
\label{app:full_table}

Tab.~\ref{tab:contrast_diff_methods_full} reports the complete comparison of All/Old/New accuracies and estimated category numbers (\#Cls) for SMILE, PHE, TALON, and CRAFT across the CUB and Stanford Cars datasets under the Strict evaluation protocol. Overall, CRAFT consistently achieves the best overall and new-class accuracies while producing substantially more accurate estimates of the underlying number of categories than prior methods. On Stanford Cars, CRAFT estimates 235 categories, the closest to the ground-truth count of 196. On CUB, CRAFT remains less stable than on Stanford Cars despite its superior recognition performance.

We further increase the code length of SMILE and PHE to 128, 256, 512, and 1024 bits. Increasing the bit budget does not resolve the representation limitations; both diagnostic metrics and accuracy worsen in our tests. From 128 to 512 bits on CUB/SCars, $d^{\mathrm{intra}}$ rises from 0.105/0.135 to 0.115/0.155 (SMILE) and from 0.202/0.242 to 0.227/0.263 (PHE), while $\mathrm{anMI}$ falls from 1.458/1.287 to 1.414/1.242 (SMILE) and from 0.900/0.711 to 0.805/0.622 (PHE). The estimated category numbers increase from 4083/6474 to 5330/7733 (SMILE) and from 514/976 to 658/1261 (PHE), far exceeding the ground-truth 200/196 classes. Thus, increasing the code length does not improve accuracy, but instead splits same-class samples into more predicted categories.

\begin{table}[h!]
\centering
\setlength{\tabcolsep}{3pt}
\small
\begin{tabular}{l|cccc|cccc}
\toprule
\multirow{2}{*}{\textbf{Method}} & \multicolumn{4}{c}{\textbf{CUB (C=200)}} & \multicolumn{4}{c}{\textbf{SCars (C=196)}} \\
\cmidrule(lr){2-5}
\cmidrule(lr){6-9}
 & \textbf{\#Cls} & \textbf{All} & \textbf{Old} & \textbf{New} & \textbf{\#Cls} & \textbf{All} & \textbf{Old} & \textbf{New} \\
\midrule
SMILE-1024bit & N/A  & N/A  & N/A  & N/A  & 7962 & 3.1 & 3.6 & 2.6 \\
SMILE-512bit  & 5330 & 9.8 & 15.2 & 4.4 & 7733 & 5.8 & 8.7 & 3.0 \\
SMILE-256bit  & 4680 & 18.5 & 30.7 & 6.4 & 7235 & 10.9 & 18.6 & 3.5 \\
SMILE-128bit  & 4083 & 26.3 & 43.7 & 9.1 & 6474 & 18.6 & 32.4 & 5.3 \\
SMILE-64bit & 2910 & 22.6 & 45.3 & 11.2 & 4788 & 16.5 & 38.2 & 6.1 \\
SMILE-32bit & 2146 & 27.3 & 52.0 & 15.0 & 2953 & 21.9 & 46.8 & 9.9 \\
SMILE-16bit & 924  & 31.9 & 52.7 & 21.5 &  896 & 27.5 & 52.5 & 15.4 \\
\midrule
PHE-1024bit &  646 & 36.4 & 59.9 & 24.6 & 1097 & 30.1 & 63.3 & 14.0 \\
PHE-512bit  &  658 & 36.8 & 59.5 & 25.4 & 1261 & 31.8 & 64.8 & 15.9 \\
PHE-256bit  &  485 & 37.2 & 59.8 & 25.9 & 1049 & 31.3 & 64.6 & 15.3 \\
PHE-128bit  &  514 & 37.6 & 55.5 & 28.7 &  976 & 32.1 & 64.8 & 16.3 \\
PHE-64bit   &  493 & 38.1 & 60.1 & 27.2 &  917 & 32.1 & 66.9 & 15.3 \\
PHE-32bit   &  474 & 38.5 & 59.9 & 27.8 &  762 & 31.5 & 64.0 & 15.8 \\
PHE-16bit   &  318 & 37.6 & 57.4 & 27.6 &  709 & 31.8 & 65.4 & 15.6 \\
\midrule
TALON       &  153 & \underline{45.5} & \underline{60.7} & \underline{37.8} & 299 & \underline{53.5} & \underline{74.2} & \underline{43.6} \\
\textbf{Ours} & 345 & \textbf{49.2} & \textbf{60.9} & \textbf{43.4} & 235 & \textbf{56.5} & \textbf{74.9} & \textbf{47.6} \\
\bottomrule
\end{tabular}
\normalsize
\caption{Comparison of estimated category numbers and accuracies on the CUB and Stanford Cars datasets. N/A indicates that the original SMILE implementation failed to run under the 1024-bit configuration on CUB.}
\label{tab:contrast_diff_methods_full}
\end{table}

\subsection{Stability and Discriminability of Other Hash-Based Methods}
\label{app:other_hash}

The stability and discriminability analysis in the main paper focuses on PHE. To examine whether the observation extends beyond PHE, we further compute $d^{\mathrm{intra}}$ and $\mathrm{anMI}$ for SMILE~\cite{SMILE} and Assignment-Driven Hash Learning (ADHL)~\cite{ADHL} on CUB and Stanford Cars. As shown in Tab.~\ref{tab:other_hash}, both hash-based methods exhibit higher intra-class inconsistency and lower dimension-wise discriminability than CRAFT, supporting the trend beyond PHE.

\begin{table}[h!]
\centering
\small
\begin{tabular}{l|cc|cc}
\toprule
\multirow{2}{*}{\textbf{Method}} & \multicolumn{2}{c|}{\textbf{CUB}} & \multicolumn{2}{c}{\textbf{SCars}} \\
 & $d^{\mathrm{intra}}\downarrow$ & $\mathrm{anMI}\uparrow$ & $d^{\mathrm{intra}}\downarrow$ & $\mathrm{anMI}\uparrow$ \\
\midrule
SMILE & 0.1441 & 0.6477 & 0.1631 & 0.5642 \\
ADHL  & 0.1288 & 0.6499 & 0.0898 & 0.5169 \\
\textbf{Ours} & \textbf{0.004} & \textbf{4.36} & \textbf{0.011} & \textbf{3.21} \\
\bottomrule
\end{tabular}
\normalsize
\caption{Intra-class inconsistency and dimension-wise discriminability of different hash-based methods and CRAFT.}
\label{tab:other_hash}
\end{table}

\subsection{Hyperparameter Sensitivity on Additional Datasets}
\label{app:sweeps}

We evaluate hyperparameter sensitivity on five additional datasets
(Food-101, Animalia, Arachnida, Fungi, and Mollusca) to verify that the
selected hyperparameters are robust across domains. For each experiment,
one hyperparameter is varied while the remaining parameters are fixed.

\subsubsection{Inference Hyperparameters}
\label{app:sweeps:infer}
\begin{figure}[ht]
\centering
\includegraphics[width=\columnwidth]{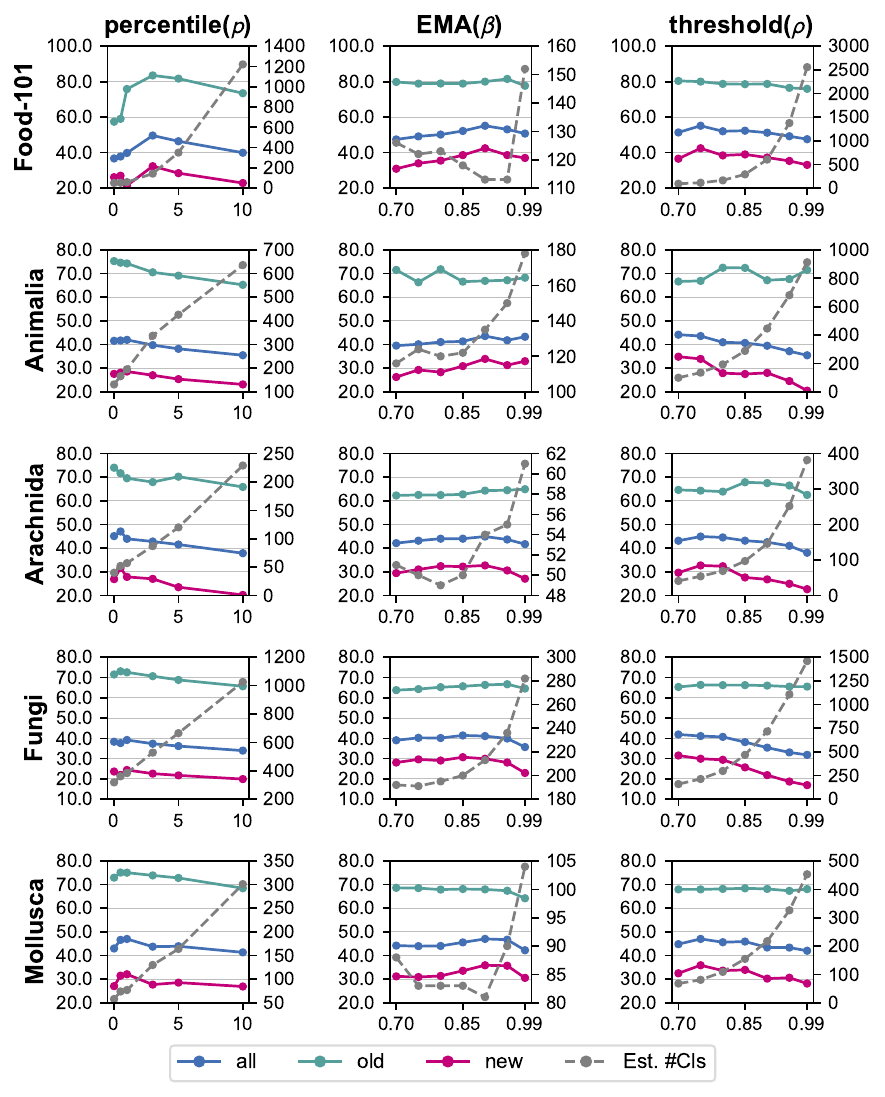}
\caption{Sensitivity of inference hyperparameters on five additional datasets.
Each column varies one hyperparameter while fixing the remaining two.}
\label{fig:sweep_infer_5}
\end{figure}

Fig.~\ref{fig:sweep_infer_5} extends the inference hyperparameter study to five additional datasets (Food-101, Animalia, Arachnida, Fungi, and Mollusca).  Overall, the qualitative trends are consistent across datasets: increasing the percentile $p$ generally produces more estimated categories, moderate EMA momentum $\beta$ yields stable performance, and overly large novel-class thresholds $\rho$ tend to over-fragment novel categories.

\begin{itemize}
\item \textbf{Percentile} ($p\in\{0,0.5,1,3,5,10\}$):
LOO percentile for computing the per-class threshold $\theta_c$.
Larger values make class assignment more conservative and increase the number of discovered classes.

\item \textbf{EMA momentum}
($\beta\in\{0.70,\ldots,0.99\}$):
Controls the update rate of novel-class prototypes.

\item \textbf{Novel-class threshold scale}
($\rho\in\{0.70,\ldots,0.99\}$):
Scales the median known-class threshold to determine the admission threshold for newly created classes.
\end{itemize}

\subsubsection{Supervised Contrastive Training Hyperparameters}
\label{app:sweeps:supcon}

\begin{figure}[ht]
\centering
\includegraphics[width=\columnwidth]{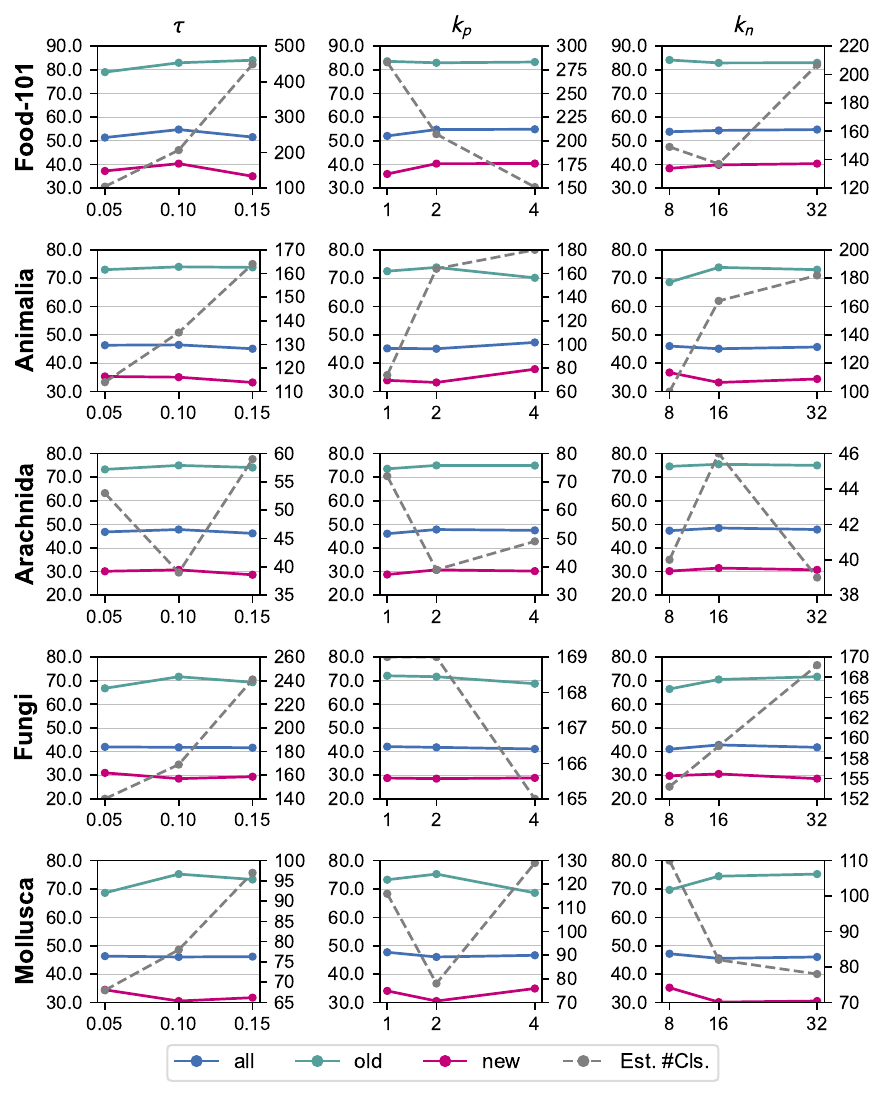}
\caption{Sensitivity of supervised contrastive training hyperparameters on five
additional datasets. Each column varies one hyperparameter while fixing
the remaining two.}
\label{fig:sweep_supcon_5}
\end{figure}

Fig.~\ref{fig:sweep_supcon_5} extends the supervised contrastive hyperparameter analysis to five additional datasets. Across datasets, the qualitative behavior remains consistent. Performance is relatively insensitive to the hard-positive count $k_p$, moderate hard-negative counts $k_n$ generally provide the best trade-off between category separation and over-fragmentation, and increasing the temperature $\tau$ tends to increase the estimated number of categories without consistently improving recognition accuracy.

\begin{itemize}
\item \textbf{Temperature} ($\tau \in \{0.05, 0.10, 0.15\}$):
Controls the sharpness of the supervised contrastive distribution. Smaller values produce sharper gradients, whereas larger values soften the contrastive objective.

\item \textbf{Hard-positive count} ($k_p \in \{1,2,4\}$):
Number of least-similar same-class samples included as positives for each anchor.

\item \textbf{Hard-negative count} ($k_n \in \{8,16,32\}$):
Number of most-similar different-class samples included as negatives for each anchor.
\end{itemize}

\subsection{Ablation: Freezing the Concept Bottleneck}
\label{app:freeze_cbl}

CRAFT separates representation learning into two phases.
Phase~1 uses BCE supervision from the image--concept matrix to ground each
CBL dimension in an explicit visual concept, without exposing the bottleneck
to class labels.
Phase~2 turns off BCE and applies only the concept-guided contrastive objective.
To examine whether the CBL should remain fixed in this phase, we compare two
variants initialized from the same Phase-1 checkpoint. The only difference is whether the contrastive gradient is allowed to update
the CBL or is restricted to the visual backbone.

As shown in Tab.~\ref{tab:freeze_cbl}, freezing the CBL improves both All and
New accuracy on all eight datasets.
Old accuracy remains comparable and is slightly lower on most datasets,
indicating that a trainable CBL can strengthen discrimination among the seen
classes, but does so at the expense of transfer to unseen categories.
The consistent gains in New accuracy outweigh this small change in known-class
performance, leading to higher overall accuracy across every dataset.

\begin{table*}[h!]
\small
\centering
\setlength{\tabcolsep}{3pt}
\begin{tabularx}{\textwidth}{l|CCC|CCC|CCC|CCC||CCC}
\toprule
\multirow{2}{*}{\textbf{Method}} & \multicolumn{3}{c|}{\textbf{CUB}} & \multicolumn{3}{c|}{\textbf{Stanford Cars}} & \multicolumn{3}{c|}{\textbf{Oxford Pets}} & \multicolumn{3}{c||}{\textbf{Food101}} & \multicolumn{3}{c}{\textbf{Average}} \\
 & All & Old & New & All & Old & New & All & Old & New & All & Old & New & All & Old & New \\
\midrule
CRAFT (Train CBL) & 47.9 & \textbf{61.9} & 40.9 & 55.9 & \textbf{75.0} & 46.7 & 73.8 & \textbf{87.9} & 66.4 & 53.3 & \textbf{83.3} & 38.0 & 57.7 & \textbf{77.0} & 48.0 \\
CRAFT (Freeze CBL) & \textbf{49.2} & 60.9 & \textbf{43.4} & \textbf{56.5} & 74.9 & \textbf{47.6} & \textbf{76.3} & 87.2 & \textbf{70.5} & \textbf{54.1} & 81.2 & \textbf{40.3} & \textbf{59.0} & 76.1 & \textbf{50.5} \\
\midrule
\multirow{2}{*}{\textbf{Method}} & \multicolumn{3}{c|}{\textbf{Animalia}} & \multicolumn{3}{c|}{\textbf{Arachnida}} & \multicolumn{3}{c|}{\textbf{Fungi}} & \multicolumn{3}{c||}{\textbf{Mollusca}} & \multicolumn{3}{c}{\textbf{Average}} \\
 & All & Old & New & All & Old & New & All & Old & New & All & Old & New & All & Old & New \\
\midrule
CRAFT (Train CBL) & 45.6 & 71.5 & 34.8 & 46.3 & \textbf{75.2} & 28.1 & 42.3 & \textbf{70.0} & 30.0 & 46.6 & \textbf{73.8} & 32.2 & 45.2 & \textbf{72.6} & 31.3 \\
CRAFT (Freeze CBL) & \textbf{47.1} & \textbf{73.3} & \textbf{36.2} & \textbf{46.8} & 73.6 & \textbf{29.9} & \textbf{42.8} & 69.3 & \textbf{31.1} & \textbf{46.7} & 72.1 & \textbf{33.2} & \textbf{45.9} & 72.1 & \textbf{32.6} \\
\bottomrule
\end{tabularx}
\normalsize
\caption{Ablation on freezing the CBL in Phase-2. Both variants use
  SupCon-only in Phase-2 (BCE off) and start from the same Phase-1 checkpoint;
  the sole difference is whether the CBL is trainable. All/Old/New accuracy
  (\%) under the strict Hungarian protocol. Freezing trades a small drop in Old for a
  larger, consistent gain in New (and All): New improves on all eight
  datasets. Best value in each column is in bold; ``Average'' is taken
  over the four datasets in its panel.}
\label{tab:freeze_cbl}
\end{table*}

This result is consistent with observations in the CBM literature:
when class supervision directly updates the concept bottleneck, the model may
exploit class-specific concept co-activation patterns as discriminative
shortcuts rather than faithfully predict whether each visual concept is
present~\cite{VLG-CBM,PPBCL,CBMI}.
For closed-set classification, this may be an acceptable trade-off in which
part of the concept fidelity and interpretability is exchanged for higher
classification accuracy.
OCD, however, fundamentally relies on transferring visual knowledge to
categories absent from training, so the same trade-off can cause the CBL to
degenerate into a classifier specialized to the known classes.
Freezing the CBL is therefore not merely a regularization choice: it protects
the transferable concept semantics established in Phase~1, while allowing the
visual backbone to refine category structure within the fixed concept
coordinates.

\subsection{Continuous Activations and Concept Guidance}
\label{app:continuous}

Since CRAFT outputs continuous concept activations rather than binary codes, we
add two controls to separate the contributions of continuous outputs and concept
guidance. (1) Binarized CRAFT binarizes the concept activations of CRAFT.
(2) Continuous keeps the same CLIP backbone, output dimension, and hard-pair
contrastive loss, removes the concept BCE supervision, and mines hard pairs by
the cosine similarity of the representation itself.

As shown in Tab.~\ref{tab:continuous}, binarization reduces the All accuracy on
CUB/Pets from 49.2/76.3 to 26.6/64.2, showing that the continuous activation
strength is important for discovery. Continuous obtains 36.2/44.7 All accuracy,
still below CRAFT, showing that continuous outputs alone cannot explain the
improvement. Both continuous outputs and concept guidance contribute.

\begin{table}[h!]
\centering
\small
\setlength{\tabcolsep}{3pt}
\begin{tabular}{l|ccc|ccc}
\toprule
\multirow{2}{*}{\textbf{Method}} & \multicolumn{3}{c|}{\textbf{CUB}} & \multicolumn{3}{c}{\textbf{Pets}} \\
 & All & Old & New & All & Old & New \\
\midrule
Binarized CRAFT & 26.6 & 43.7 & 18.0 & 64.2 & 86.6 & 52.4 \\
Continuous      & 36.2 & 49.4 & 29.6 & 44.7 & 62.4 & 35.4 \\
\textbf{CRAFT}  & \textbf{49.2} & \textbf{60.9} & \textbf{43.4} & \textbf{76.3} & \textbf{87.2} & \textbf{70.5} \\
\bottomrule
\end{tabular}
\normalsize
\caption{Contributions of continuous activations and concept guidance on CUB and Pets.}
\label{tab:continuous}
\end{table}

\subsection{Robustness to Query Order}
\label{sec:query_order}

OCD is naturally sensitive to the order of the query stream, since categories
are created irreversibly and novel prototypes are updated online. We therefore
randomly shuffle the query streams of CUB and Oxford Pets with eleven seeds,
while keeping the trained model and inference settings unchanged.

As shown in Tab.~\ref{tab:shuffle_ablation}, our method maintains relatively
stable accuracy across different query orders. Across the eleven CUB query
orders, the mean All, Old, and New accuracy is $49.2\pm0.5$, $60.0\pm0.8$,
and $43.7\pm0.9$, respectively, remaining close to the default-order results.
On Oxford Pets, the mean All, Old, and New accuracy is $74.0\pm0.9$,
$88.2\pm2.3$, and $66.5\pm1.9$, respectively, with the mean All and New
accuracy decreasing from $76.3$ and $70.5$ under the default order. In
comparison, the estimated category number shows larger variations, ranging
from $228$ to $388$ on CUB and from $44$ to $62$ on Oxford Pets. This
discrepancy indicates
that different query orders can alter the specific merging and splitting
trajectory of novel categories, while having a more limited effect on the
overall recognition accuracy. These results demonstrate that our method is
generally stable under query shuffling, while also reflecting the inherent
order sensitivity of streaming category discovery.
\begin{table}[ht]
\centering
\small
\setlength{\tabcolsep}{3pt}
\begin{tabular}{l|l cccc}
\toprule
Dataset & Seed & All  & Old  & New  & Est. \#Cls \\
\midrule
\multirow{12}{*}{CUB}& 0 & 49.1 & 61.1 & 43.1 & 371 \\
 & 1 & 49.0 & 59.9 & 43.5 & 366 \\
 & 2 & 50.5 & 60.7 & 45.4 & 290 \\
 & 3 & 48.8 & 60.2 & 43.1 & 382 \\
 & 4 & 48.8 & 60.2 & 43.1 & 291 \\
 & 5 & 49.0 & 60.2 & 43.4 & 364 \\
 & 6 & 49.3 & 58.6 & 44.6 & 289 \\
 & 7 & 48.8 & 60.5 & 43.0 & 228 \\
 & 8 & 48.9 & 60.4 & 43.1 & 388 \\
 & 9 & 49.6 & 58.9 & 44.9 & 284 \\
 & 10 & 49.0 & 59.4 & 43.7 & 323 \\
\cmidrule{2-6}
 & mean$\pm$std & $49.2_{\pm0.5}$ & $60.0_{\pm0.8}$ & $43.7_{\pm0.9}$ & $325_{\pm52}$ \\
\midrule
\multirow{12}{*}{Pets}
 & 0 & 74.5 & 87.8 & 67.5 & 59 \\
 & 1 & 73.9 & 87.0 & 67.1 & 56 \\
 & 2 & 75.0 & 90.1 & 67.1 & 50 \\
 & 3 & 73.9 & 86.4 & 67.4 & 62 \\
 & 4 & 72.2 & 90.9 & 62.5 & 44 \\
 & 5 & 75.3 & 86.7 & 69.3 & 47 \\
 & 6 & 74.9 & 86.6 & 68.8 & 54 \\
 & 7 & 73.0 & 85.5 & 66.4 & 53 \\
 & 8 & 73.2 & 86.5 & 66.1 & 59 \\
 & 9 & 74.4 & 91.5 & 65.5 & 51 \\
 & 10 & 73.7 & 91.5 & 64.3 & 49 \\
\cmidrule{2-6}
 & mean$\pm$std & $74.0_{\pm0.9}$ & $88.2_{\pm2.3}$ & $66.5_{\pm1.9}$ & $53_{\pm6}$ \\
\bottomrule
\end{tabular}
\normalsize
\caption{Per-seed results for the query-shuffle ablation on CUB and Pets (seeds 0--10).}
\label{tab:shuffle_ablation}
\end{table}

\subsection{Comparison of Different Backbones}

All methods in Tab.~\ref{tab:SOTA} use ViT-B/16: CRAFT and TALON use CLIP, while the others use DINO. Baseline results are taken from the literature, except the TALON results on the iNaturalist subsets, which we reproduced.

We compare DINO ViT-B/16, DINOv2 ViT-B/14, and CLIP ViT-B/16 under the same training and inference pipeline, with the results reported in Tab.~\ref{tab:backbone_comparison}. CLIP improves the average All, Old, and New accuracy of DINO from $46.0\%$, $69.0\%$, and $34.3\%$ to $52.4\%$, $74.1\%$, and $41.5\%$, respectively. TALON~\cite{TALON} similarly observes that CLIP outperforms DINO on fine-grained benchmarks such as Stanford Cars and Food101, attributing this advantage to large-scale image--text pretraining. While our DINO--CLIP comparison supports this observation, DINOv2 further improves the average results to $57.2\%$, $78.1\%$, and $46.6\%$, outperforming CLIP by $4.8$, $4.0$, and $5.1$ percentage points. This suggests that the original gap between DINO and CLIP should not be interpreted as a general advantage of vision--language pretraining over purely visual self-supervision. Large-scale and carefully curated visual pretraining can also provide a strong basis for concept learning and novel-category transfer.

The relative advantage further varies across data domains. CLIP performs best on Stanford Cars, Oxford Pets, and Food101, whose objects and discriminative attributes are likely better covered by Internet image--text data and readily described through language concepts. In contrast, DINOv2 achieves the highest All and New accuracy on CUB and all four iNaturalist subsets. These natural-species datasets rely more heavily on subtle, localized, and domain-specific morphological differences that may not be fully expressed in generic image descriptions. By combining large-scale curated visual data with image-level self-distillation and patch-level masked learning~\cite{DINOv2}, DINOv2 can preserve richer local and part-level structures. This property is complementary to CRAFT: DINOv2 provides fine-grained visual evidence, while our image--concept supervision organizes it into explicit and transferable part--attribute coordinates.

\begin{table*}[t]
  \centering
  \setlength{\tabcolsep}{5pt}
  \
  \begin{tabular}{l| c |cccccccc||c}
    \toprule
    Backbone
      & Metric
      & CUB
      & SCars
      & Pets
      & Food
      & Animalia
      & Arachnida
      & Fungi
      & Mollusca
      & Average \\
    \midrule

    \multirow{3}{*}{DINO ViT-B/16}
      & All
      & 40.6 & 27.8 & 71.4 & 37.5
      & 49.4 & 49.8 & 41.5 & 50.1
      & 46.0 \\
      & Old
      & 58.2 & 48.1 & 85.1 & 70.1
      & 67.2 & 78.3 & 71.3 & 74.0
      & 69.0 \\
      & New
      & 31.7 & 18.0 & 64.3 & 20.9
      & 42.0 & 31.9 & 28.3 & 37.4
      & 34.3 \\

    \midrule

    \multirow{3}{*}{DINOv2 ViT-B/14}
      & All
      & \textbf{60.8} & 54.6 & 70.1 & 53.4
      & \textbf{57.0} & \textbf{56.2}
      & \textbf{47.9} & \textbf{57.6}
      & \textbf{57.2} \\
      & Old
      & \textbf{72.2} & 71.5 & 83.6 & \textbf{82.8}
      & \textbf{73.4} & \textbf{82.1}
      & \textbf{78.8} & \textbf{80.6}
      & \textbf{78.1} \\
      & New
      & \textbf{55.1} & 46.4 & 63.0 & 38.4
      & \textbf{50.2} & \textbf{39.9}
      & \textbf{34.1} & \textbf{45.4}
      & \textbf{46.6} \\

    \midrule

    \multirow{3}{*}{CLIP ViT-B/16}
      & All
      & 49.2 & \textbf{56.5} & \textbf{76.3} & \textbf{54.1}
      & 47.1 & 46.8 & 42.8 & 46.7
      & 52.4 \\
      & Old
      & 60.9 & \textbf{74.9} & \textbf{87.2} & 81.2
      & 73.3 & 73.6 & 69.3 & 72.1
      & 74.1 \\
      & New
      & 43.4 & \textbf{47.6} & \textbf{70.5} & \textbf{40.3}
      & 36.2 & 29.9 & 31.1 & 33.2
      & 41.5 \\

    \bottomrule
  \end{tabular}
  \caption{Comparison of different visual backbones on eight
  datasets under strict accuracy (\%). The best result for each dataset
  and metric is highlighted in bold.}
  \label{tab:backbone_comparison}
\end{table*}

\subsection{Robustness to Training Seed}
\label{app:training_seed}

Tab.~\ref{tab:training_seed_ablation} evaluates sensitivity to the training
seed while keeping the data split fixed. The seed controls the initialization
of the linear CBL, training-batch order, and data-augmentation randomness,
allowing us to isolate the effect of stochastic training. Across three seeds,
CRAFT achieves $49.0\pm1.4\%$ All and $43.7\pm2.0\%$ New accuracy on CUB, and
$56.8\pm0.7\%$ All and $48.7\pm1.1\%$ New accuracy on Stanford Cars. These
results remain above the previous state of the art, showing that CRAFT's
performance gains are robust to training randomness, although the estimated
category count exhibits variation.

  \begin{table}[ht]
  \centering
  \small
  \setlength{\tabcolsep}{3pt}
  \begin{tabular}{l|lcccc}
  \toprule
  Dataset & Seed & All & Old & New & Est. \#Cls \\
  \midrule
  \multirow{4}{*}{CUB}
   & 1027 & 47.6 & 59.0 & 41.8 & 435 \\
   & 1028 & 49.2 & 60.9 & 43.4 & 345 \\
   & 1029 & 50.2 & 59.1 & 45.8 & 239 \\
  \cmidrule{2-6}
   & mean$\pm$std & $49.0_{\pm1.4}$ & $59.7_{\pm1.1}$ & $43.7_{\pm2.0}$ & $340_{\pm98}$ \\
  \midrule
  \multirow{4}{*}{Scars}
   & 1027 & 57.6 & 73.6 & 49.8 & 287 \\
   & 1028 & 56.5 & 74.9 & 47.6 & 235 \\
   & 1029 & 56.2 & 72.0 & 48.6 & 317 \\
  \cmidrule{2-6}
   & mean$\pm$std & $56.8_{\pm0.7}$ & $73.5_{\pm1.5}$ & $48.7_{\pm1.1}$ & $280_{\pm41}$ \\
  \bottomrule
  \end{tabular}
  \normalsize
  \caption{Per-seed results over three independently trained models on CUB and
  Stanford Cars (Scars).}
  \label{tab:training_seed_ablation}
  \end{table}

\subsection{Robustness to the VLM}
\label{app:vlm}

Concept annotations can vary with the VLM used. To evaluate robustness, we
replace Qwen3-VL-235B with Llama-4-Maverick-17B-128E for concept extraction.
CRAFT achieves $48.7/62.2/42.0\%$ All/Old/New accuracy on CUB and
$69.3/85.9/60.6\%$ on Pets. The All accuracy on both datasets still exceeds
all baselines in Tab.~\ref{tab:SOTA}, showing that CRAFT remains
competitive with a different VLM.

\section{Computational Efficiency Analysis}
\label{sec:complexity}

CRAFT performs online category assignment in a high-dimensional concept
space, raising a natural question: does the richer representation incur
substantial computational or resource overhead? We examine this question
progressively from end-to-end training cost to the actual cost of processing
an individual query, including training time, runtime decomposition,
per-query computation, and online latency and memory.

All experiments are conducted on a single NVIDIA RTX~4090 GPU.
Training and complete evaluation use a batch size of 256, while the
online inference experiment uses a batch size of one to reflect the
streaming nature of OCD. CRAFT is trained for 50 epochs with BCE,
followed by 10 epochs of supervised contrastive learning, with one
complete evaluation after each epoch.

\subsection{End-to-End Training Time}

We first examine whether concept learning introduces an excessive
end-to-end training cost. Tab.~\ref{tab:training_time} reports the
wall-clock time on four standard OCD benchmarks. SMILE,
PHE, and TALON are trained for 100 epochs on an NVIDIA RTX~3090. For CRAFT,
the reported time includes both training stages, all 60 scheduled
evaluations, data loading, and checkpoint saving.

Since these results are obtained under different hardware, software
environments, and training schedules, they provide an indicative
comparison of practical cost rather than a strictly controlled speed
benchmark. Nevertheless, the complete CRAFT pipeline remains within a
practical runtime range and does not exhibit an abnormal training burden
from its concept learning and contrastive refinement stages.

\begin{table}[t]
\centering
\setlength{\tabcolsep}{6.8pt}
\begin{tabular}{l|cccc}
\toprule
Method & CUB & SCars & Food & Pets \\
\midrule
SMILE & 4204.9 & 5846.7 & 27000.7 & 2646.5 \\
PHE   & 3300.0 & 5313.6 & 22765.7 & 2287.9 \\
TALON & 1452.3 & 1823.2 & 12157.5 & 1074.5 \\
CRAFT & 1060.3 & 1793.3 & 12157.1 & 710.5 \\
\bottomrule
\end{tabular}
\caption{End-to-end training time in seconds.}
\label{tab:training_time}
\end{table}

\subsection{Runtime Decomposition}

We next decompose the runtime of CRAFT in
Tab.~\ref{tab:runtime_breakdown}. The BCE and SupCon times are
averaged over 50 and 10 epochs, respectively, while the evaluation
time is averaged over the 60 complete evaluation calls.

The two training stages have similar per-epoch costs across all four
datasets, indicating that the dominant expense remains visual feature
learning. Under our evaluation-every-epoch protocol, complete
evaluation accounts for $64.2\%$--$72.3\%$ of the total wall-clock
time, mainly because every call processes the full query stream.
This effect is most visible on Food101, whose larger query set increases
the duration of each evaluation to 146.46 seconds.

\begin{table}[t]
\centering
\begin{tabular}{l|cccc}
\toprule
Dataset
& \shortstack{BCE\\(s/epoch)}
& \shortstack{SupCon\\(s/epoch)}
& \shortstack{Eval.\\(s/call)}
& \shortstack{Eval.\\share} \\
\midrule
CUB   & 5.22  & 5.15  & 11.63  & 65.8\% \\
SCars & 8.86  & 8.87  & 20.04  & 67.1\% \\
Food  & 50.99 & 51.19 & 146.46 & 72.3\% \\
Pets  & 3.71  & 3.63  & 7.61   & 64.2\% \\
\bottomrule
\end{tabular}%
\caption{Runtime decomposition of CRAFT.}
\label{tab:runtime_breakdown}
\end{table}

\subsection{Per-Query Computational Cost}

Having established the overall training cost, we turn to the central
inference-time concern: whether category assignment in a high-dimensional
concept space requires substantial additional computation.
Tab.~\ref{tab:inference_complexity} reports the arithmetic cost of
processing one query image. GFLOPs are measured with a batch size of one
using \texttt{fvcore} and include visual encoding, concept prediction,
prototype matching, and online prototype update. Data loading and
offline metric computation are excluded, and one multiply--accumulate
operation is counted as two FLOPs.

The ViT-B/16 visual encoder contributes a constant 33.734 GFLOPs per
query. In comparison, the complete concept inference process adds only
0.00064--0.00445 GFLOPs. Although this cost varies with the concept
vocabulary size $|A|$ and the average number of active prototypes $K$,
it accounts for at most $0.0132\%$ of the complete forward pass.
Thus, within the evaluated scale, high-dimensional concept assignment
does not become a major arithmetic bottleneck.

\begin{table}[t]
\centering
\begin{tabular}{l|cccc}
\toprule
Dataset
& $|A|$
& Avg. $K$
& \shortstack{Concept\\GFLOPs}
& \shortstack{Total\\GFLOPs} \\
\midrule
CUB   & 776  & 244.8 & 0.00118 & 33.735 \\
SCars & 2200 & 280.0 & 0.00349 & 33.738 \\
Food  & 3198 & 182.7 & 0.00445 & 33.739 \\
Pets  & 577  & 38.5  & 0.00064 & 33.735 \\
\bottomrule
\end{tabular}%
\caption{Per-query computational cost of CRAFT.}
\label{tab:inference_complexity}
\end{table}

\begin{table}[h!]
\centering
\small
\setlength{\tabcolsep}{2.4pt}
\begin{tabular}{l|l|cccc}
\toprule
Dataset & Method
& \shortstack{Latency\\(ms)}
& \shortstack{Backbone\\(ms)}
& \shortstack{Decision\\(ms)}
& \shortstack{Memory\\(GB)} \\
\midrule
\multirow{2}{*}{CUB}
& PHE   & 4.03 & 3.86 & 0.169 & 0.37 \\
& CRAFT & 3.57 & 3.50 & 0.069 & 0.66 \\
\midrule
\multirow{2}{*}{SCars}
& PHE   & 4.03 & 3.85 & 0.183 & 0.37 \\
& CRAFT & 3.74 & 3.63 & 0.110 & 0.67 \\
\midrule
\multirow{2}{*}{Food}
& PHE   & 3.98 & 3.89 & 0.089 & 0.37 \\
& CRAFT & 3.63 & 3.53 & 0.094 & 0.67 \\
\midrule
\multirow{2}{*}{Pets}
& PHE   & 3.89 & 3.87 & 0.015 & 0.37 \\
& CRAFT & 3.67 & 3.63 & 0.048 & 0.66 \\
\bottomrule
\end{tabular}
\normalsize
\caption{Online single-query inference efficiency.}
\label{tab:online_inference}
\end{table}

\subsection{Online Single-Query Latency and Memory}
\label{subsec:online_latency}

FLOPs alone do not fully capture practical overhead from memory access,
kernel execution, and dynamic prototype operations. We therefore measure
the actual batch-size-one streaming cost and compare CRAFT with the
representative hash-based method PHE under the same protocol. Both
methods use a fixed query order and FP32 precision, and latency is
measured with GPU synchronization after a warm-up phase.

The one-time initialization of known-class hash centers for PHE and
class prototypes and thresholds for CRAFT is excluded from latency,
while its storage remains included in the peak allocated memory.
Tab.~\ref{tab:online_inference} decomposes the complete latency into
backbone encoding and online decision. The latter includes concept
matching and prototype update for CRAFT, and Hamming matching and
category creation for PHE.

CRAFT processes each query in 3.57--3.74 ms, while PHE requires
3.89--4.03 ms. Because the two methods use different architectures and
visual backbones, these values should not be interpreted as a strictly
controlled speed comparison. Instead, they show that both methods
support millisecond-level online inference and that their total latency
is dominated by visual encoding.

For CRAFT, the online decision itself requires only 0.048--0.110 ms,
corresponding to approximately $1.3\%$--$2.9\%$ of the complete latency.
Even as the concept dimension varies from 577 to 3198, the measured
decision cost remains below 0.11 ms. This result is consistent with the
GFLOPs analysis and indicates that high-dimensional concept matching
does not emerge as the practical inference bottleneck under the tested
settings. CRAFT uses 0.66--0.67 GB of peak inference memory, compared
with approximately 0.37 GB for PHE, while both remain below 0.7 GB in
the single-query setting.

\section{Additional Visualization Analysis}
\label{app:additional_visualizations}

\begin{figure*}[h!]
\centering
\includegraphics[width=\textwidth]{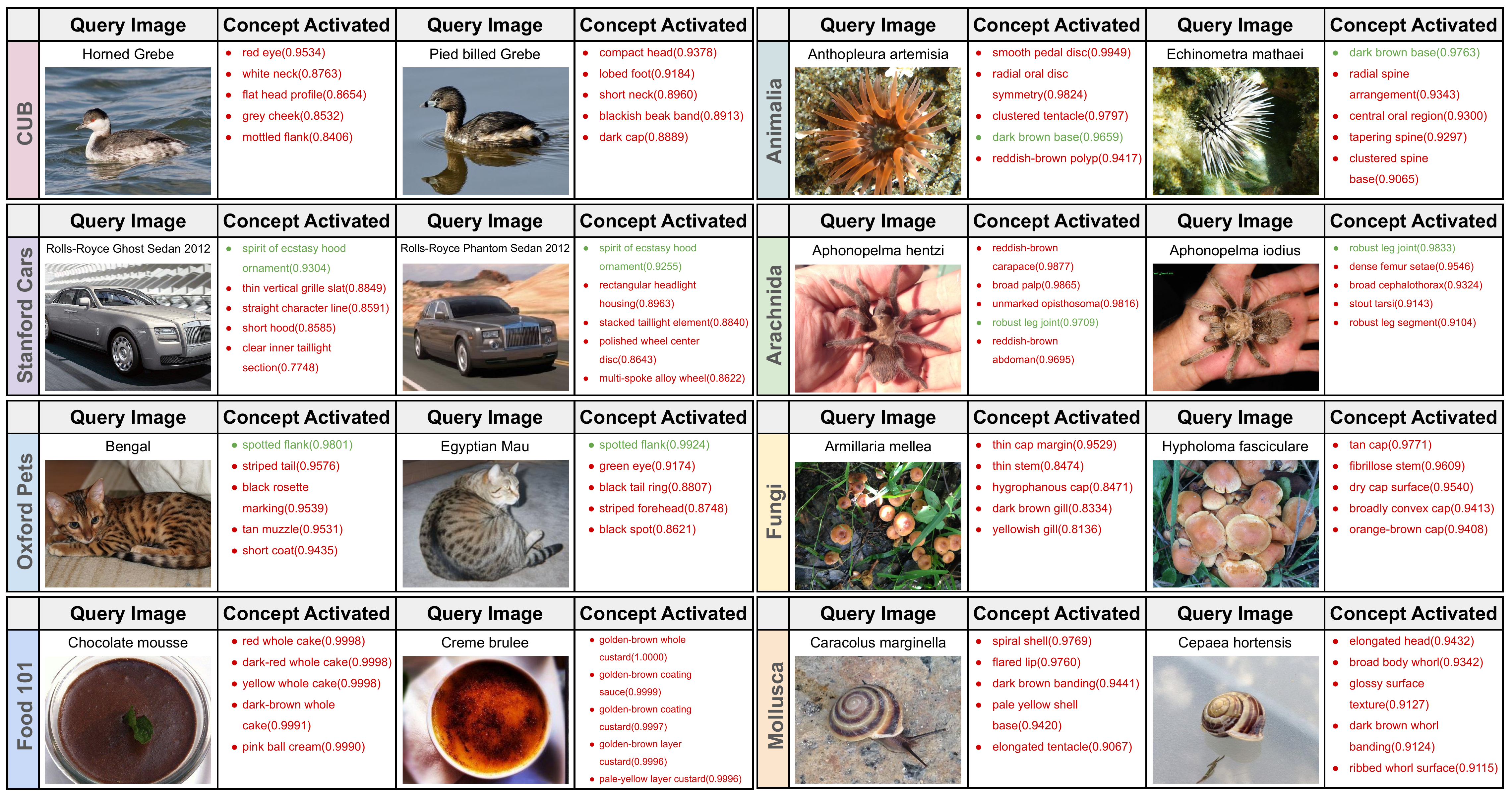}
\caption{Cross-class discriminativeness of concept activations.
Each block shows a pair of visually similar \emph{different-class} query images
together with CRAFT's top activated concepts and activation scores. Green marks
the overlap between the two patterns and red their differences. Across all eight
datasets, visually similar categories exhibit distinct concept activation
patterns.}
\label{fig:inter_compare}
\end{figure*}

\begin{figure*}[h!]
\centering
\includegraphics[width=\textwidth]{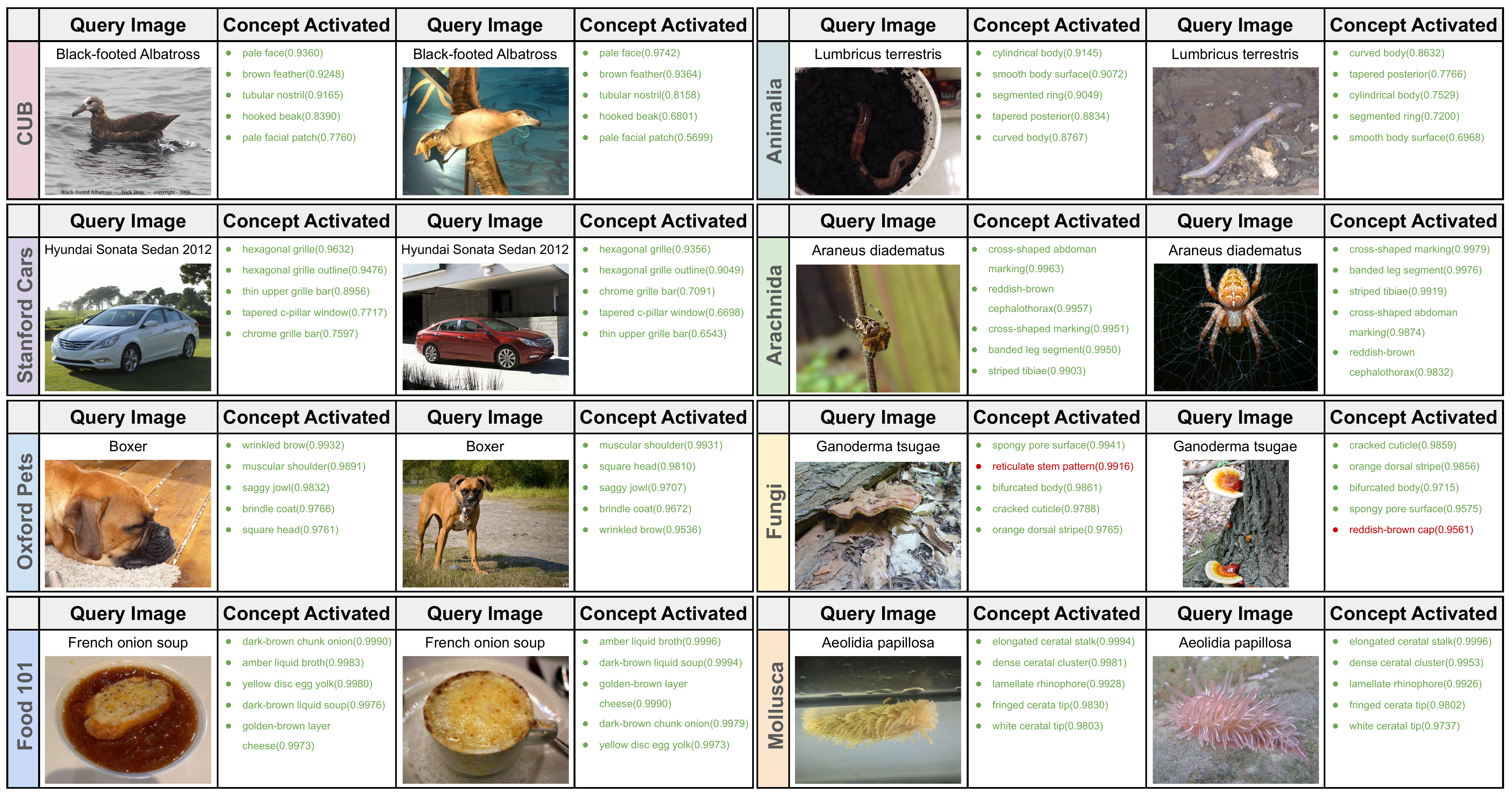}
\caption{Intra-class invariance of concept activations.
Each block shows a pair of visually dissimilar \emph{same-class} query images
together with CRAFT's top activated concepts and activation scores. Green marks
overlap between the two patterns and red their differences. Across all eight
datasets, same-class pairs exhibit consistent concept activation patterns.}
\label{fig:intra_compare}
\end{figure*}

\subsection{Qualitative Analysis of Concept Activations}
\label{app:concept_activation}

We visualize the top activated concepts and scores $\sigma(f(x))$ for challenging
query-image pairs from all eight datasets. Green denotes concepts shared by the
pair and red denotes concepts active in only one image. The visualizations test
whether the representation separates similar images from different classes while
remaining stable across dissimilar images from the same class.

\subsubsection{Cross-Class Discriminativeness}
\label{app:concept_activation:inter}

Fig.~\ref{fig:inter_compare} pairs visually similar images from different
classes. The pairs share few highly activated concepts (predominantly
\textcolor{red}{red}), even when their overall appearance is close. For example,
the two Grebes differ in head profile and neck color, and the two Rolls-Royce
models differ in grille, body-line, and taillight concepts. These distinctions
provide cues for separating fine-grained categories.

\subsubsection{Intra-Class Invariance}
\label{app:concept_activation:intra}

Fig.~\ref{fig:intra_compare} pairs visually different images from the same
class, such as curled and outstretched earthworms or close-up and full-body
Boxers. Their dominant concepts remain shared (predominantly
\textcolor{ForestGreen}{green}). The remaining differences are largely
view-dependent or occluded details, while the category-defining concepts stay
stable across pose and imaging conditions.

Together, the visualizations show distinct concept patterns across similar
classes and stable patterns within a class.

\section{Limitations Discussion}
\label{app:limitations_discussion}

The concept-construction pipeline depends on the accuracy and consistency of the
underlying VLM and LLM. Extraction or canonicalization errors can therefore
propagate into $\mathbf{O}$, despite the deterministic post-processing stages.
Prompt iteration and manual review help mitigate these errors, but do not remove
the dependence on the models. An important direction for future work is a more
efficient and accurate concept-construction pipeline with stronger automatic
quality control.

\end{document}